%% file: main_techreport.tex
\documentclass[a4paper,twocolumn,sourcefonts]{rawmantic}

\usepackage{colortbl}
\usepackage{multirow}
\usepackage{pifont}
\usepackage{cuted}      

\input{preamble}

\title{MARS: Segment Anything via Correspondence Matching}
\runningtitle{MARS: Segment Anything via Correspondence Matching}

\author{Yufei Deng$^{1,2*}$, \quad Youmin Zhang$^{2}$, \quad Junchao Yuan$^{2,3}$, \quad Chenyang Fu$^{2,4}$,  \quad Yuchen Wan$^{2,4}$ \\ Rong Xiao$^{1,\dagger}$, \quad Fabio Tosi$^{5}$, \quad Matteo Poggi$^{5}$}
\affiliations{$^{1}$Sichuan University \qquad $^{2}$RAWMANTIC (Chengdu Yuan Sanwei Technology Co., Ltd.) \\ $^{3}$Tianjin University \qquad $^{4}$University of Electronic Science and Technology of China \qquad $^{5}$University of Bologna}
\authornote{$^{*}$Work was done during the internship at RAWMANTIC \qquad $^{\dagger}$Corresponding author}

\reporttype{Technical Report}
\date{December 2026}
\projectpage{https://dyfffffer.github.io/mars/}
\addlink{\raisebox{-0.25ex}{\includegraphics[height=1em]{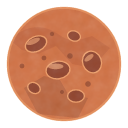}}}{Demo}{https://mars.raw3d.xyz/}
\addlink{\faGithub}{Code}{https://github.com/RawmanticAI/MARS1.0}
\addlink{\faDatabase}{Dataset}{https://github.com/Rawmantic/Dataset3D}
\addlink{\raisebox{-0.25ex}{\includegraphics[height=1em]{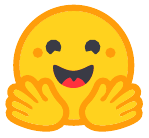}}}{Hugging Face}{https://huggingface.co/RawmanticAI/MARS1.0}

\input{sec/0_abstract}

\begin{document}
\maketitle

\input{sec/1_intro}
\input{sec/2_related}

\input{sec/3_method}
\input{sec/4_experiments}

\input{sec/5_conclusion}

\input{sec/X_suppl}

\clearpage
\twocolumn
{
    \bibliographystyle{ieeenat_fullname}
    \bibliography{main}
}

\end{document}

%% file: preamble.tex
\definecolor{fabiocolor}{RGB}{125,40,200}

\definecolor{accent}{HTML}{4F36B0}  
\definecolor{grpband}{HTML}{F1ECF7}
\definecolor{oursrow}{HTML}{F6F1FA}  
\definecolor{qlow}{HTML}{C0504D}
\definecolor{qmed}{HTML}{E3A21A}
\definecolor{qhigh}{HTML}{4E9A51}
\definecolor{dgreen}{RGB}{0,125,0}
\definecolor{dred}{RGB}{185,0,0}
\definecolor{firstAmber}{HTML}{F3BE72}
\definecolor{secondAmber}{HTML}{F8D9A6}
\definecolor{thirdAmber}{HTML}{FCEED3}
\newcommand{\firstcell}[1]{\cellcolor{firstAmber}\textbf{#1}}
\newcommand{\secondcell}[1]{\cellcolor{secondAmber}#1}
\newcommand{\thirdcell}[1]{\cellcolor{thirdAmber}#1}
\newcommand{\tablestyle}{\arrayrulecolor{accent}\setlength{\heavyrulewidth}{0.9pt}\setlength{\lightrulewidth}{0.45pt}\setlength{\cmidrulewidth}{0.45pt}}
\newcommand{\yes}{\textcolor{dgreen}{\ding{51}}}
\newcommand{\no}{\textcolor{dred}{\ding{55}}}

%% file: sec/0_abstract.tex
\abstract{%
Promptable segmentation tells a model \emph{where} the target is but not \emph{what} it looks like, so even correct point prompts can leak into the background or leave holes. We recast the task as correspondence matching and introduce MARS: each positive point becomes a \emph{visual prompt} pairing its position with the image feature sampled there, and a ViT matches these prompts against the whole image before a DPT head decodes the mask. Trained on MARSET, a new dataset of high-resolution renders with pixel-accurate masks, MARS outperforms SAM and HQ-SAM in most settings, keeps improving as prompts are added, and transfers to specialized domains and one-shot segmentation.%
}

\teaser{%
    \includegraphics[width=\textwidth]{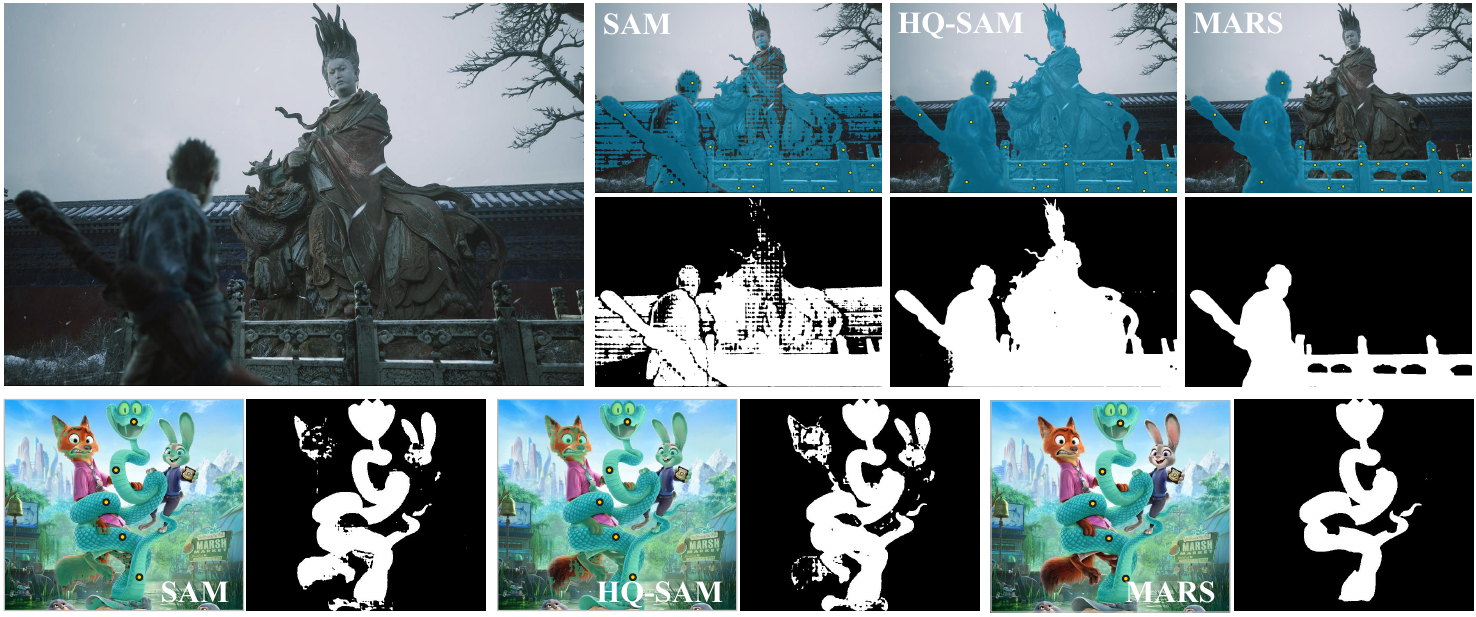}\vspace{-0.2cm}
  \caption{\textbf{Correct positive prompts do not always yield the intended segmentation.} Top example: too many points can aggravate background inclusion. Bottom example: even five points on the snake still produce masks with other characters and background fragments.}
  \label{fig:teaser}
}

%% file: sec/1_intro.tex
\section{Introduction}

Semantic segmentation assigns a category to each pixel based on image content and seeks consistent predictions within semantic regions \citep{csurka2023semantic}. At the level of its objective, this can be understood as matching pixels by semantic content: pixels with similar semantics receive the same label, and together they form a segmentation target. This view runs through convolutional~\cite{long2015fully,zhao2017pyramid,chen2018encoder} and transformer-based~\cite{zheng2021rethinking,xie2021segformer} segmentation, and through mask-classification frameworks that match queries to dense image features~\cite{cheng2021perpixel,cheng2022masked}. Promptable segmentation adds an input prompt, such as points, boxes, or masks, that specifies which target to segment~\cite{sofiiuk2021ritm,liu2023simpleclick,kirillov2023segment}. Segment Anything (SAM)~\cite{kirillov2023segment} and its successors~\cite{ke2023segment,huang2024focsam,ravi2024sam2,carion2025sam3} have made this setting a general-purpose interface for dense prediction, assuming the user provides a good prompt.

However, even a good prompt does not always yield the accurate, complete mask the user desires. \cref{fig:teaser} shows persistent failures of state-of-the-art models~\cite{kirillov2023segment,ke2023segment} when prompted with multiple points within the same target: with more or fewer prompts, the background or neighboring objects are often absorbed into the mask.
Extensions that improve boundary details~\cite{ke2023segment}, refine target features with click guidance~\cite{huang2024focsam} or memory~\cite{ravi2024sam2}, or extend the prompt vocabulary with concepts~\cite{carion2025sam3} leave unchanged the underlying mechanism by which a prompt identifies its target.

We attribute these failures to a distributional gap between prompt representations and image features. Prompts commonly used by SAM and similar models, namely positional encodings, type embeddings, and text embeddings, derive from coordinates, discrete labels, and language, and are not inherently aligned with image features. Accordingly, they identify where the target is but carry no information about its appearance, which the decoder must infer indirectly.

We therefore return to the fundamental objective of segmentation: identifying semantically corresponding pixels from image evidence. We introduce MARS, a promptable segmentation model that uses image features at prompted locations as visual cues for correspondence matching. MARS samples the image feature at each prompted point and combines it with positional information to form a \emph{visual prompt} that carries both the target's location and appearance, narrowing the gap to the image features. Before mask prediction, this prompt interacts with features across the image, using the prompted point as a reference to establish correspondences and inform region assignment, recovering the full target while reducing background inclusion.

Implementing this design raises two challenges. The first is dense propagation, since SAM-style models exchange information across image tokens only sparsely~\cite{liu2024segnext}. We therefore replace the decoder with a joint ViT-DPT model~\cite{ranftl2021vision,yang2024depth} and add a feature-fusion branch for recovering thin structures. The second is supervision, since existing datasets~\cite{lin2014coco,deng2024coconut,gupta2019lvis,kirillov2023segment} often contain boundaries that miss object contours or filled-in holes, which makes training noisy and benchmarking unreliable. We therefore introduce MARSET, a large-scale dataset with 1.04M images and 34.33M high-resolution image--mask pairs.
Experiments on multiple public datasets show strong segmentation performance compared with existing approaches, while one-shot evaluation and specialized-domain datasets demonstrate generalization and robustness.

Our contributions are summarized as follows:
\begin{itemize}
    \item We propose MARS, a correspondence-matching framework for point-prompted segmentation that uses the image feature at each prompted point as a target cue and matches it against features across the image to predict the complete target mask.
    \item MARS revises standard SAM-like architectures with a joint ViT-DPT decoder for dense information propagation, and a feature-fusion network that preserves thin structures.
    \item We introduce MARSET, a collection of 1.04M high-resolution images with 34.33M image--mask pairs and highly accurate labels.
\end{itemize}

%% file: sec/2_related.tex
\begin{figure*}[t]
    \centering
    \includegraphics[width=\textwidth,clip]{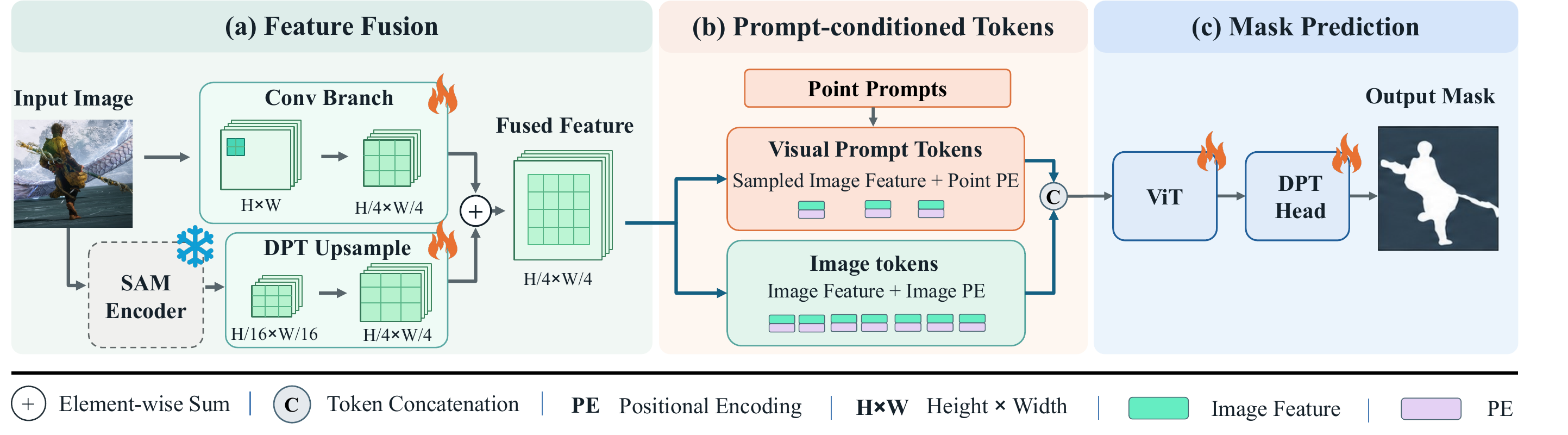}\vspace{-0.3cm}
    \caption{\textbf{Overview of MARS.} \textbf{(a)} A frozen SAM encoder (snowflake) feeds a DPT Upsample module, in parallel with a convolutional branch on the RGB image; their sum is the fused feature at $\frac{1}{4}$ resolution. \textbf{(b)} Visual prompt tokens combine the fused feature sampled at each positive point with a point positional encoding (PE), while image tokens combine the fused feature with an image PE. \textbf{(c)} Both token sets are concatenated and processed jointly by a ViT, and a DPT head decodes the output mask. Flames mark trainable modules.}
    \label{fig:architecture}
\end{figure*}

\section{Related Work}

\subsection{Semantic Segmentation as Semantic Matching}

Semantic segmentation can be viewed as correspondence matching grounded in image content, with shared category labels linking semantically related pixels \citep{csurka2023semantic}.

Early CNN-based frameworks learned pixel-to-category mappings from hierarchical visual features. FCN enabled end-to-end dense prediction \citep{long2015fully}, PSPNet aggregated multi-scale regional context \citep{zhao2017pyramid}, and DeepLabv3+ combined context modeling with boundary refinement \citep{chen2018encoder}. In these frameworks matching happens implicitly, through a learned classifier from image features to category labels.

Later methods make the grouping more explicit.
OCRNet relates each pixel to object-region representations \citep{yuan2020object}, while transformer-based methods model long-range relationships through content-dependent attention. Specifically, SETR used global self-attention for dense prediction \citep{zheng2021rethinking}, while SegFormer fused hierarchical features with a lightweight MLP decoder \citep{xie2021segformer}. These models aggregate distant image information according to feature affinities, providing evidence for semantic matching.

Mask classification organizes segmentation around regions by jointly predicting binary masks and their categories. MaskFormer used learned queries for these predictions \citep{cheng2021perpixel}, while Mask2Former restricted cross-attention to predicted mask regions and unified semantic, instance, and panoptic segmentation \citep{cheng2022masked}. These frameworks determine region membership through interactions between query representations and dense image features.

Unlike methods mentioned so far, promptable segmentation adds a further requirement: matching needs a reference for the prompted target. Our method derives this reference directly from visual features at prompted locations and lets it interact with features across the image, establishing target-to-region correspondences before mask prediction.

\subsection{Promptable Segmentation}
Click-based methods learn to associate spatial cues with target regions by jointly processing prompts and image features. RITM uses clicks and mask feedback to guide target prediction \citep{sofiiuk2021ritm}, while SimpleClick embeds click information for joint processing with image features in a vision transformer \citep{liu2023simpleclick} and SegNext represents prompts densely and fuses them with image features to reach high-quality masks \citep{liu2024segnext}. SAM forms point tokens from positional and type embeddings and combines them with image features in its mask decoder \citep{kirillov2023segment}. The target's appearance must therefore be inferred from the image during this interaction, rather than supplied by the point token itself.

SAM-based extensions improve target detail or enrich the information used to identify the target. HQ-SAM improves fine structures and boundaries \citep{ke2023segment}, while FocSAM uses dynamic-window attention and pixel-wise dynamic activation to refine target features under click guidance before final mask decoding \citep{huang2024focsam}. SAM 2 retains target information across video frames through streaming memory \citep{ravi2024sam2}, and SAM 3 uses concept prompts, including text and image exemplars, to specify the instances to segment \citep{carion2025sam3}. These works broaden how targets are represented or specified, but to our knowledge none gives the point prompt itself an appearance reference sampled from the image.

In contrast, reference-guided methods provide a visual example of the target directly. PerSAM extracts target information from a reference image and mask to guide SAM through target-guided attention and semantic prompting \citep{zhang2023personalize}. Matcher \citep{liu2024matcher} uses cross-image feature correspondences to generate prompts for SAM and select mask proposals, while VRP-SAM \cite{sun2024vrpsam} adds an encoder that turns an annotated reference image into prompts for SAM. These methods use visual references to transfer target information across images. Our method instead uses visual content at prompted locations as the reference for correspondence matching within the same image.

\subsection{Correspondence Matching}

Correspondence matching is a fundamental component of stereo matching \cite{tosi2025survey}, structure-from-motion (SfM) \cite{arrigoni2025taxonomy}, and simultaneous localization and mapping (SLAM) \cite{tosi2026nerfs}, enabling precise scene understanding by identifying corresponding image locations across different viewpoints. 
Learned matchers and flow estimators extend this to dense or detector-free settings \cite{sarlin2020superglue,sun2021loftr,teed2020raft}, and features from large pretrained models support zero-shot semantic correspondence across different instances and categories \cite{oquab2024dinov2,zhang2023tale}.

Concerning segmentation, recent methods such as Matcher \citep{liu2024matcher} and PerSAM \citep{zhang2023personalize}  also employ feature matching to generate prompts for one-shot or few-shot segmentation, which are then passed to models in the Segment Anything family, including SAM \citep{kirillov2023segment}, SAM 2 \citep{ravi2024sam2}, and HQ-SAM \citep{ke2023segment}, to produce segmentation masks. For these methods, matching therefore stays outside the decoder, and the prompt SAM receives is unchanged. In contrast, in this work we explore correspondence matching as a means of rethinking how prompts are used for segmentation, with the goal of improving segmentation accuracy.

%% file: sec/3_method.tex
\section{Method}
\label{sec:method}

Given an image $I\in\mathbb{R}^{H\times W\times 3}$ and a set of positive points $\mathcal{P}=\{p_j\}_{j=1}^{K}$ on a target, MARS predicts its corresponding binary mask $\hat{M}\in[0,1]^{H\times W}$. Our model is designed to specifically address three connected requirements: (i) recovering fine structures despite features being spatially compressed, (ii) identifying what to match from sparse prompts, and (iii) propagating these references into a dense representation.
\cref{fig:architecture} shows an overview of our architecture, where the SAM encoder is kept frozen, while a feature fusion network and the decoder are trained.
MARS first enriches the SAM features with local image evidence through a feature fusion network (\cref{sec:feature_fusion}). Then, it constructs visual prompts from these fine-structured features at the selected locations (\cref{sec:visual_correspondence}).
Finally, a vision transformer (ViT) jointly processes the prompts and the image tokens, and a Dense Prediction Transformer (DPT)~\citep{ranftl2021vision} head decodes the resulting target-conditioned features into the mask (\cref{sec:matching_decoder}). 
To train MARS, we introduce a dedicated, highly accurate dataset (\cref{sec:method_data}).

\begin{figure}[t]
    \centering
    \includegraphics[width=\columnwidth]{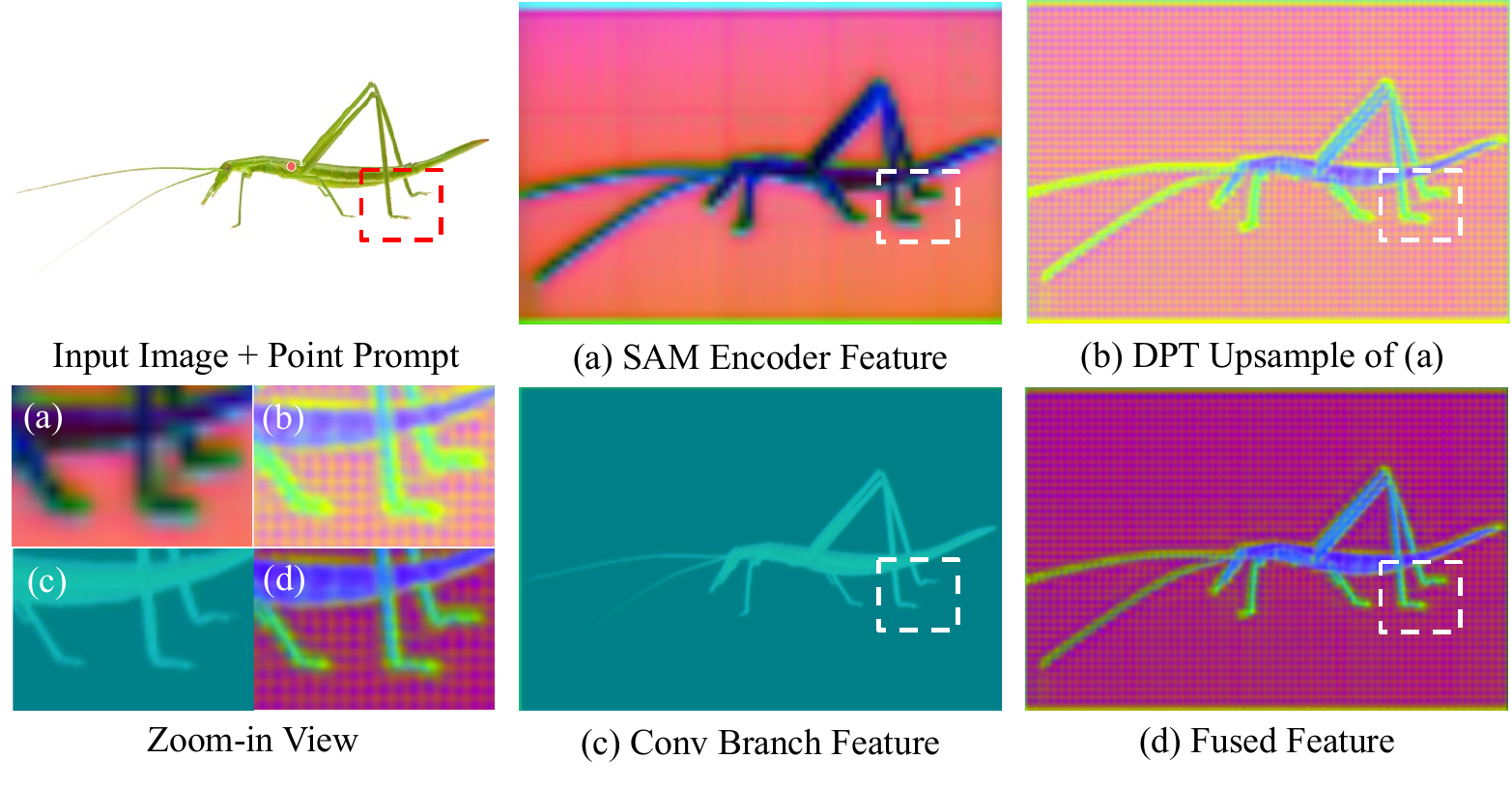}\vspace{-0.3cm}
    \caption{\textbf{Visualization of various features.} 
    (a) SAM encoder: coarse, grid-like. (b) DPT upsampling: sharper, boundaries still coarse. (c) Conv branch: fine details, homogeneous. (d) Fused: fine details and discriminative responses.
    }
    \label{fig:fusion_feature_comparison}
\end{figure}

\subsection{Feature Fusion for Fine Structures}
\label{sec:feature_fusion}

Recovering thin structures depends first on whether the features supplied to the visual prompts and matching process retain sufficient local detail, which our feature fusion module aims to enhance. Without such a module, both image tokens and visual prompts are derived from the final SAM embedding $S\in\mathbb{R}^{C\times \frac{H}{16}\times\frac{W}{16}}$. This spatial compression weakens the cues that distinguish thin structures and narrow gaps from their surroundings, as neighboring foreground and background pixels are aggregated into a coarser representation (\cref{fig:fusion_feature_comparison}(a)). Even when the ViT aggregates global context, local distinctions that are weakly represented in its input remain hard to recover. We therefore enrich the SAM representation with features extracted directly from the RGB image before prompt-to-image matching, using the feature fusion network in \cref{fig:architecture}(a).

\begin{figure}[t]
    \centering
    \includegraphics[width=\columnwidth,trim=0bp 0bp 0bp 0bp,clip]{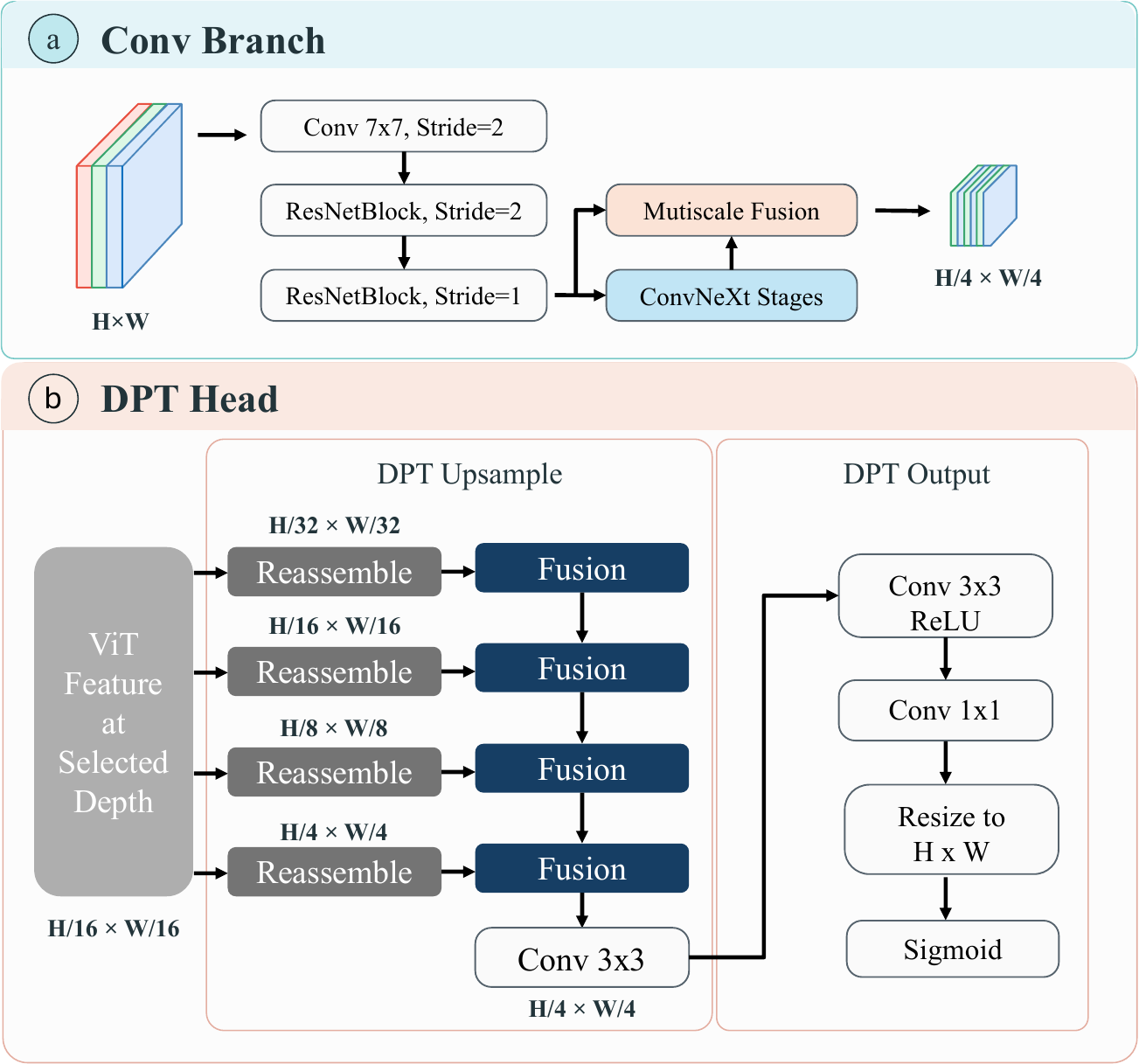}
    \caption{\textbf{Feature fusion modules.} (a) A convolutional branch extracts local RGB features at $\frac{1}{4}$ resolution. (b) DPT head consists of a DPT Upsample and a DPT Output module. }
    \label{fig:fusion_module_details}
\end{figure}

The network combines two sources of information at $\frac{1}{4}$ of the input resolution (\cref{fig:fusion_module_details}): a DPT-based~\citep{ranftl2021vision} upsample module $U$ and a convolutional encoder $G$ operating directly on the RGB image. The module $U$ transforms the SAM embedding into multi-scale representations that are progressively integrated through coarse-to-fine fusion and residual convolutions, producing a feature map at $\frac{H}{4}\times\frac{W}{4}$ resolution. This learnable refinement combines information across scales and adjusts local responses using neighboring context, improving the spatial organization of boundary responses. However, all scale branches originate from the same low-resolution SAM embedding, so the available detail remains limited by what that embedding retains: upsampling alone cannot recover fine structures or precise boundaries that are already lost (\cref{fig:fusion_feature_comparison}(b)).

To add spatial detail, the convolutional encoder $G$ extracts features directly from the RGB image, bypassing the stride-16 SAM representation. It consists of local convolutions and residual blocks~\cite{he2016deep}, followed by four ConvNeXt-Small~\cite{liu2022convnet} stages (\cref{fig:fusion_module_details}(a)). Its multiscale features are fused and upsampled through U-Net-style skip connections to a $1/4$-resolution map, learning responses to contours, thin structures, and narrow gaps (\cref{fig:fusion_feature_comparison}(c)). These features are then fused with the upsampled SAM features through two convolutional layers, supplying detail that the SAM embedding represents weakly (\cref{fig:fusion_feature_comparison}(d)).

\subsection{Visual Prompts for Correspondence}
\label{sec:visual_correspondence}

Visual prompts are the core of MARS. Here, we first discuss why positional prompts alone fall short, then we introduce how visual prompts can support them in our design.

\textbf{Limitations of positional prompts.} Recent promptable segmentation models, such as SAM, let users specify targets through prompts such as points and boxes. These are converted into embeddings that encode position and prompt type, and are processed with learnable mask tokens through attention over image embeddings to produce the mask.

\begin{figure}[t]
    \centering
    \input{fig/visual_prompt_combined_labels.tex}\vspace{-1.5cm}
    \caption{\textbf{Visual prompts improve target localization.} Adding the local image feature (b) to SAM's point prompt (a) concentrates the mask logits (cosine similarity with the mask token) on the target and suppresses background responses.}
    \label{fig:visual_prompt_combined}
\end{figure}
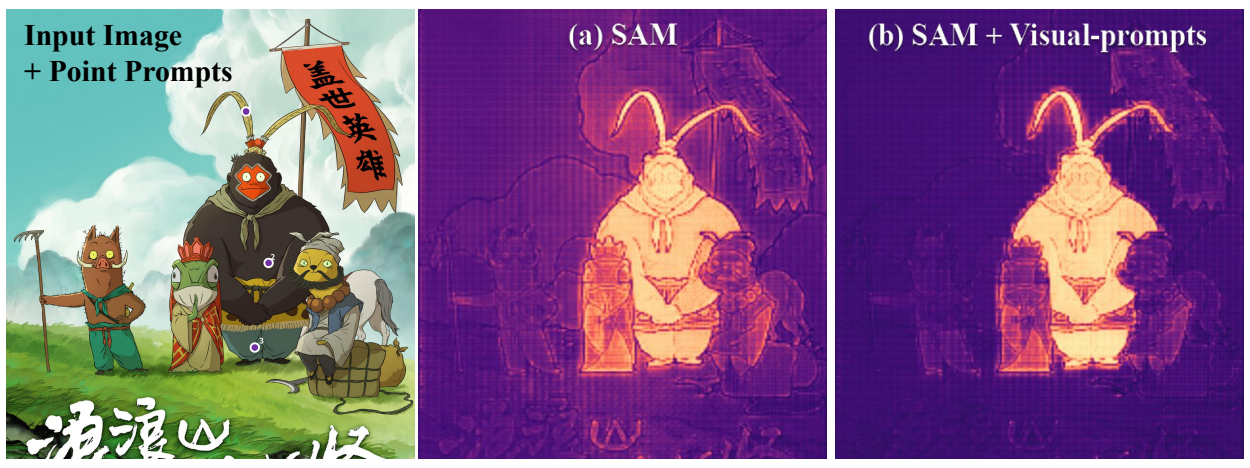

We argue that a fundamental limitation of this paradigm is the lack of explicit visual grounding in the prompt. A positive point specifies a location on the target but not its texture, color, or shape, so the decoder must establish the correspondence to the target's appearance implicitly, through later attention over image features. This indirect association is ambiguous, particularly with nearby objects or complex boundaries, and can produce noisy predictions, inaccurate boundaries, or unintended foreground regions (\cref{fig:visual_prompt_combined}, where feature similarity hardly separates the target from other foreground subjects).

This observation motivates us to rethink how prompts should be represented. Rather than treating them as a mere spatial or semantic indicators, we believe that \textbf{a prompt should also carry the visual evidence of the target it refers to}. For point-based prompting, the image feature sampled at the prompted location provides a direct visual description of the target, complementing the spatial information encoded by the point coordinates. By explicitly associating these two sources of information, the prompt can establish a more direct connection with the target's appearance before interacting with the global image representation.

\begin{figure}[t]
    \centering
    \includegraphics[width=\linewidth]{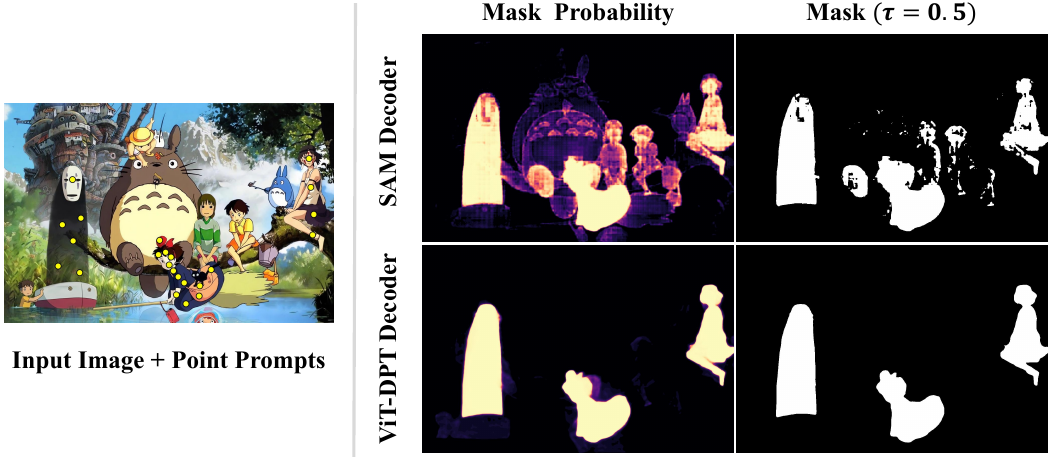}
    \caption{\textbf{Limitations of SAM-style decoding.} With the same prompts, SAM's decoder yields scattered, background-leaking responses, while our ViT-DPT decoder produces coherent target responses and cleaner masks.}
    \label{fig:decoder_probability}
\end{figure}

\textbf{Visual Prompts.}
Motivated by the above observation, we introduce a visually grounded prompt representation that explicitly associates user prompts with local image features. Given the high-resolution features $F\in\mathbb{R}^{C\times\frac{H}{4}\times \frac{H}{4}}$ obtained from the feature fusion network, and a positive point $p_j$, we extract the image feature at the prompted location and combine it with its positional encoding 
\begin{equation}
    t_j \;=\; \underbrace{\Phi(F,p_j)}_{\text{appearance}} \;+\; \underbrace{\gamma(p_j)}_{\text{position}},
    \label{eq:visual_prompt}
\end{equation}
where $\Phi(F,p)\in\mathbb{R}^{C}$ is the feature $F$ at the location of $p$, sampled by bilinear interpolation, and $\gamma(\cdot)$ is a positional encoding function~\cite{tancik2020fourier} applied to the coordinates. The fine-structured feature $\Phi(F,p)$ enables the prompt to provide a precise representation of the target aimed at segmentation.

\begin{table*}[!t]
    \centering
    \begin{minipage}{\textwidth}
        \centering
        \small
        \renewcommand{\arraystretch}{1.25}
        \setlength{\tabcolsep}{4pt}
        \tablestyle
        \newcommand{\cellstack}[2][c]{%
            \ensuremath{\vcenter{\hbox{\shortstack[#1]{#2}}}}%
        }
        \newcommand{\qL}{\textcolor{qlow}{$\bullet$}\,Low}
        \newcommand{\qM}{\textcolor{qmed}{$\bullet$}\,Medium}
        \newcommand{\qH}{\textcolor{qhigh}{$\bullet$}\,High}
        \newcommand{\oc}{\cellcolor{oursrow}}
        \caption{\textbf{Comparison of segmentation datasets.} Quality levels reflect our qualitative assessment of boundary
        alignment, hole preservation, and annotation completeness. Dots mark quality: \textcolor{qlow}{$\bullet$}~low, \textcolor{qmed}{$\bullet$}~medium, \textcolor{qhigh}{$\bullet$}~high.}\vspace{-0.3cm}
        \begin{tabular*}{\textwidth}{@{\extracolsep{\fill}}lcccccc@{}}
            \toprule
                & COCO \citep{lin2014coco}
                & COCONut-S \citep{deng2024coconut}
                & LVIS-v1 \citep{gupta2019lvis}
                & SA-1B \citep{kirillov2023segment}
                & HQSeg-44K \citep{ke2023segment}
                & \oc\textbf{MARSET} (Ours) \\
            \midrule
            \rowcolor{grpband}
            \textbf{Images} & 123K & 118K & $\sim$120K$^{\dagger}$ & 11M & 44,320 & \oc\textbf{1.04M} \\

            \textbf{Image-mask pairs} & 0.9M & 1.54M & $\sim$1.51M$^{\dagger}$ & 1.1B & 44,320 & \oc\textbf{34.33M} \\

            \rowcolor{grpband}
            \textbf{Mask quality} & \qL & \qM & \qM & \qM & \qH & \qH \\

            \textbf{Mask annotation}
                & \cellstack{Manual}
                & \cellstack{Model annotation +\\Human verification}
                & \cellstack{Manual}
                & \cellstack{Automatic\\SAM generation}
                & \cellstack{Manual}
                & \oc\cellstack{UE-rendered} \\

            \rowcolor{grpband}
            \textbf{Image resolution}
                & \cellstack{Mostly\\$480 \times 640$}
                & \cellstack{Mostly\\$480 \times 640$}
                & \cellstack{Mostly\\$480 \times 640$}
                & \cellstack{Short side \\ length: 1500}
                & \cellstack{Min: $224 \times 224$ \\ Max: $2736 \times 3648$}
                & \oc\shortstack{$1080 \times 1920$} \\
            \bottomrule
        \end{tabular*}
    \label{tab:segmentation_dataset_comparison}
    \end{minipage}
    \par\medskip\medskip
    \begin{minipage}{\textwidth}
        \centering
        \includegraphics[width=\textwidth]{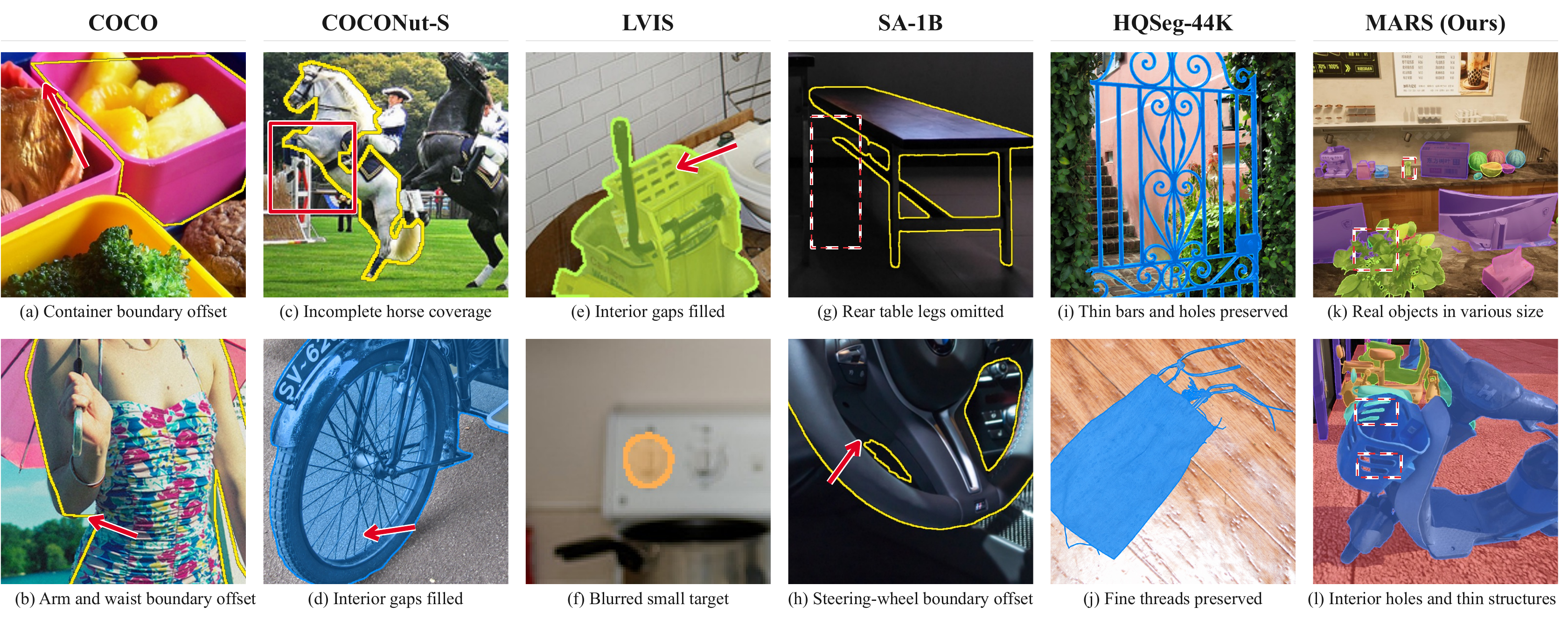}\vspace{-0.3cm}
        \captionof{figure}{\textbf{Annotation quality across datasets.} Columns: COCO~\citep{lin2014coco}, COCONut-S~\citep{deng2024coconut}, LVIS-v1~\citep{gupta2019lvis}, SA-1B~\citep{kirillov2023segment}, HQSeg-44K~\citep{ke2023segment}, and MARSET (ours). (a--h) Boundary misalignment, incomplete coverage, filled interior gaps and blurred small targets. (i--l) Fine structures and interior holes are preserved. Yellow contours mark annotation boundaries; \textcolor{red}{red arrows and boxes} mark regions of interest.}\vspace{0.5cm}
        \label{fig:dataset_annotation_limitations}
    \end{minipage}
\end{table*}

\textbf{Joint processing.}
We further integrate the prompts into the image representation. Firstly, we tokenize the fused feature $F$ by a $4\times4$ projection convolution $\mathcal{P}_4$ with stride 4, which matches the required patch size of general ViT input. The same function $\gamma(\cdot)$ is applied on the image coordinates to get the positional encoding of the image features. Then the visual prompts $\mathcal{T}=[t_1,\dots,t_K]$ are appended to the image tokens $\mathcal{X}=[x_1,\dots,x_{hw}]$, and self-attention models their interactions jointly,
\begin{equation}
    Z^{(0)} = \big[\,\mathcal{X};\ \mathcal{T}\,\big], \qquad Z^{(\ell)} = T_\ell\big(Z^{(\ell-1)}\big),
\end{equation}
where $T_\ell$ is the $\ell$-th transformer block.
This lets the prompt take part in visual feature reasoning, while keeping direct access to the appearance extracted at the prompted location.
After the interaction, the prompt tokens are discarded, and the updated image tokens are passed to the DPT head (\cref{sec:matching_decoder}).
By explicitly grounding prompts in local visual evidence and integrating them into image feature processing, our approach aims to reduce the ambiguity in prompt-conditioned target identification and facilitate more accurate pixel-level segmentation.

\subsection{Dense matching with ViT and DPT}
\label{sec:matching_decoder}

Visual prompts provide local appearance cues that must be propagated across the image to identify the complete target. However, SAM-style decoders have two architectural limitations in leveraging these cues (\cref{fig:decoder_probability}):

\textbf{(i) Bottlenecked target representation.} The mask token plays a dual role in SAM's decoder: it must aggregate information from potentially multiple prompt tokens to identify the intended target, while simultaneously serving as the target representation for computing mask logits through feature similarity with image tokens. Consequently, a single token must summarize potentially complex prompt information while also capturing sufficient visual characteristics to distinguish the target from its surroundings. This places substantial demands on the mask token, potentially limiting its representational capacity and resulting in ambiguous foreground-background discrimination. 

\textbf{(ii) Limited spatial interaction among image tokens.} In the two-way transformer decoder of SAM, image tokens are updated through cross-attention with prompt tokens and mask token, without direct self-attention among image tokens. Consequently, spatial information exchange between different image locations relies on indirect interactions through these sparse tokens, potentially limiting the integration of visual evidence across distant object regions and thin connecting structures.

These considerations motivate our ViT-DPT decoder. The ViT jointly processes prompt and image tokens, so they attend to each other and image tokens exchange spatial context. Multi-level image tokens $\mathcal{X}^{(\ell_1)},\dots,\mathcal{X}^{(\ell_L)}$ are fused by a DPT head~\citep{ranftl2021vision} and the resized logits pass through a sigmoid $\sigma$ to give the foreground probability map,
\begin{equation}
    \hat{M} = \sigma\Big(\mathrm{Resize}\big(\mathrm{DPT}\big(\mathcal{X}^{(\ell_1)},\dots,\mathcal{X}^{(\ell_L)}\big)\big)\Big).
\end{equation}

\subsection{Training Dataset Construction and Loss}
\label{sec:method_data}

\noindent\textbf{Limitations of Existing Datasets.} Existing datasets such as COCO~\citep{lin2014coco}, COCONut-S~\citep{deng2024coconut}, LVIS-v1~\citep{gupta2019lvis}, and SA-1B~\citep{kirillov2023segment} are valuable for training but contain annotation errors, including boundaries misaligned with object contours and wrongly filled interior holes (\cref{fig:dataset_annotation_limitations}). These errors add noise to supervision and make evaluation unreliable, since flawed reference masks keep metrics from reflecting true quality. Human assessment, as used in SAM~\citep{kirillov2023segment}, mitigates this but is labor-intensive and subjective. HQSeg-44K~\citep{ke2023segment} improves annotations and preserves fine structures, but its 44K images are too few for training large-scale models.

\noindent\textbf{MARSET Dataset.} To address the limitations of existing datasets, we introduce MARSET, a large-scale dataset designed to provide high-quality pixel-level annotations at scale. MARSET comprises 1.04M images and 34.33M corresponding image-mask pairs, each with a resolution of $1080\times1920$. The dataset is constructed from high-fidelity, real-world 3D assets assembled into diverse and realistic scenes by Unreal Engine (UE) artists. By assigning independent semantic labels to individual 3D assets and rendering the scenes in UE, we automatically obtain precise pixel-level annotations. This construction process provides high-resolution visual details for reliable visual matching, together with accurate semantic masks for dense supervision. A comparison of dataset scales is presented in \cref{tab:segmentation_dataset_comparison}.

\noindent\textbf{Training Loss.} We supervise model training using a combination of binary cross-entropy and Dice loss~\citep{milletari2016v}. 

%% file: fig/visual_prompt_combined_labels.tex
\setlength{\unitlength}{0.0019929\columnwidth}%
\begin{picture}(501.75,249.25)(0,-48)
  \put(0,0){\includegraphics[width=\columnwidth,trim=0 17bp 0 0,clip]{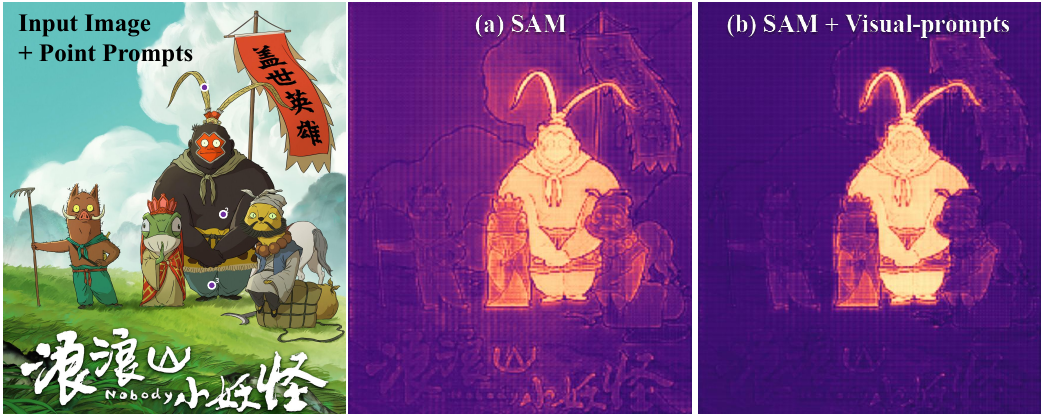}}
\end{picture}

%% file: sec/4_experiments.tex
\section{Experiments}
\label{sec:experiments}

\subsection{Experimental Setup}

\textbf{Training.} We freeze the pre-trained ViT-H SAM encoder and train all other modules for 40,000 iterations with a learning rate of $1\times10^{-5}$ and a total batch size of 64 on 8 NVIDIA L40 GPUs. For each target, we sample 1 to 10 positive points from its ground-truth mask. In both training and evaluation, a single point favors the foreground center, and multiple points favor the centers of spatially distributed regions. A fixed random seed ensures identical point sampling across all methods and experiments. Further details are in the supplementary material.

\textbf{Evaluation Metrics.} Following previous works~\cite{ke2023segment}, we evaluate segmentation performance using mask mIoU and boundary mBIoU. 
In all tables, the best, second-best, and third-best results are highlighted with decreasing shades of amber, with the best also in bold.

\begin{table}[t]
\centering
\scriptsize
\renewcommand{\arraystretch}{1.2}
\setlength{\tabcolsep}{1.3pt}
\tablestyle
\caption{\textbf{Ablation study} on the HQSeg-44K evaluation set (mIoU, \%). Components are added progressively to SAM retrained on COCONut-S with a frozen encoder. Our final model is shaded.}\vspace{-0.3cm}
\label{tab:ablation}
\begin{tabular*}{\columnwidth}{@{\extracolsep{\fill}}cl cccc ccc@{}}
\toprule
 & & \multicolumn{4}{c}{Configuration} & \multicolumn{3}{c}{\# points (mIoU$\uparrow$)} \\
\cmidrule(lr){3-6}\cmidrule(lr){7-9}
 & Model & \shortstack{Visual\\Prompt} & Decoder & \shortstack{Feat.\\Fusion} & \shortstack{Train\\Data} & 1 & 5 & 100 \\
\midrule
\textbf{\textcolor{accent}{(a)}} & SAM~\citep{kirillov2023segment} & \no & Two-way & \no & COCONut-S & 55.19 & 68.23 & 60.08 \\
\textbf{\textcolor{accent}{(b)}} & + Visual prompt & \yes & Two-way & \no & COCONut-S & 56.87 & 74.70 & 70.25 \\
\textbf{\textcolor{accent}{(c)}} & + ViT-DPT dec. & \yes & ViT-DPT & \no & COCONut-S & \thirdcell{65.75} & \thirdcell{82.30} & \thirdcell{84.85} \\
\textbf{\textcolor{accent}{(d)}} & + MARSET & \yes & ViT-DPT & \no & MARSET & \secondcell{69.71} & \firstcell{84.13} & \secondcell{88.11} \\
\rowcolor{oursrow}\textbf{\textcolor{accent}{(e)}} & + Fusion (\textbf{MARS}) & \yes & ViT-DPT & \yes & MARSET & \firstcell{71.29} & \secondcell{84.10} & \firstcell{88.20} \\
\bottomrule
\end{tabular*}
\end{table}

\begin{table}[t]
\centering
\scriptsize
\setlength{\tabcolsep}{2.4pt}
\renewcommand{\arraystretch}{1.12}
\tablestyle
\caption{\textbf{Comparison with SAM and HQ-SAM} with 1, 5 and 100 randomly sampled foreground points, identical for all methods. Each method reports mIoU and mBIoU (\%, $\uparrow$)}\vspace{-0.3cm}
\label{tab:benchmark}
\begin{tabular*}{\columnwidth}{@{\extracolsep{\fill}}l cc cc cc@{}}
\toprule
 & \multicolumn{2}{c}{SAM~\citep{kirillov2023segment}} & \multicolumn{2}{c}{HQ-SAM~\citep{ke2023segment}} & \multicolumn{2}{c}{\textbf{MARS} (ours)} \\
\cmidrule(lr){2-3}\cmidrule(lr){4-5}\cmidrule(lr){6-7}
Prompts & mIoU$\uparrow$ & mBIoU$\uparrow$ & mIoU$\uparrow$ & mBIoU$\uparrow$ & mIoU$\uparrow$ & mBIoU$\uparrow$ \\
\midrule
\rowcolor{grpband}\multicolumn{7}{@{}l}{\footnotesize\textsc{COCO 2017}} \\
1 pt & \secondcell{53.69} & \secondcell{49.12} & \thirdcell{52.70} & \thirdcell{47.88} & \firstcell{73.28} & \firstcell{66.20} \\
5 pts & \secondcell{71.32} & \secondcell{64.19} & \thirdcell{71.15} & \thirdcell{63.83} & \firstcell{73.28} & \firstcell{66.20} \\
100 pts & \thirdcell{46.08} & \thirdcell{38.98} & \secondcell{55.93} & \secondcell{48.29} & \firstcell{75.17} & \firstcell{66.84} \\
\midrule
\rowcolor{grpband}\multicolumn{7}{@{}l}{\footnotesize\textsc{COCONut-S}} \\
1 pt & \secondcell{57.36} & \secondcell{54.21} & \thirdcell{54.95} & \thirdcell{51.64} & \firstcell{62.10} & \firstcell{58.25} \\
5 pts & \secondcell{73.14} & \secondcell{68.77} & \thirdcell{71.31} & \thirdcell{66.89} & \firstcell{74.04} & \firstcell{69.89} \\
100 pts & \thirdcell{41.19} & \thirdcell{36.68} & \secondcell{52.31} & \secondcell{47.19} & \firstcell{75.51} & \firstcell{72.00} \\
\midrule
\rowcolor{grpband}\multicolumn{7}{@{}l}{\footnotesize\textsc{LVIS v1}} \\
1 pt & \firstcell{59.91} & \firstcell{57.85} & \secondcell{57.35} & \secondcell{55.16} & \thirdcell{54.74} & \thirdcell{52.48} \\
5 pts & \thirdcell{63.99} & \thirdcell{61.46} & \secondcell{64.66} & \secondcell{61.95} & \firstcell{69.86} & \firstcell{67.52} \\
100 pts & \thirdcell{28.59} & \thirdcell{25.74} & \secondcell{41.67} & \secondcell{38.26} & \firstcell{71.89} & \firstcell{70.08} \\
\midrule
\rowcolor{grpband}\multicolumn{7}{@{}l}{\footnotesize\textsc{HQSeg-44K}} \\
1 pt & \thirdcell{44.23} & \thirdcell{35.97} & \firstcell{81.90} & \firstcell{70.80} & \secondcell{71.29} & \secondcell{64.12} \\
5 pts & \thirdcell{81.90} & \thirdcell{70.80} & \firstcell{86.46} & \firstcell{77.97} & \secondcell{84.10} & \secondcell{76.68} \\
100 pts & \thirdcell{74.55} & \thirdcell{63.55} & \secondcell{84.78} & \secondcell{76.14} & \firstcell{88.20} & \firstcell{81.62} \\
\bottomrule
\end{tabular*}
\end{table}

\begin{figure}[t]
    \centering
    \includegraphics[clip,trim=0cm 0cm 0cm 0cm,width=\columnwidth]{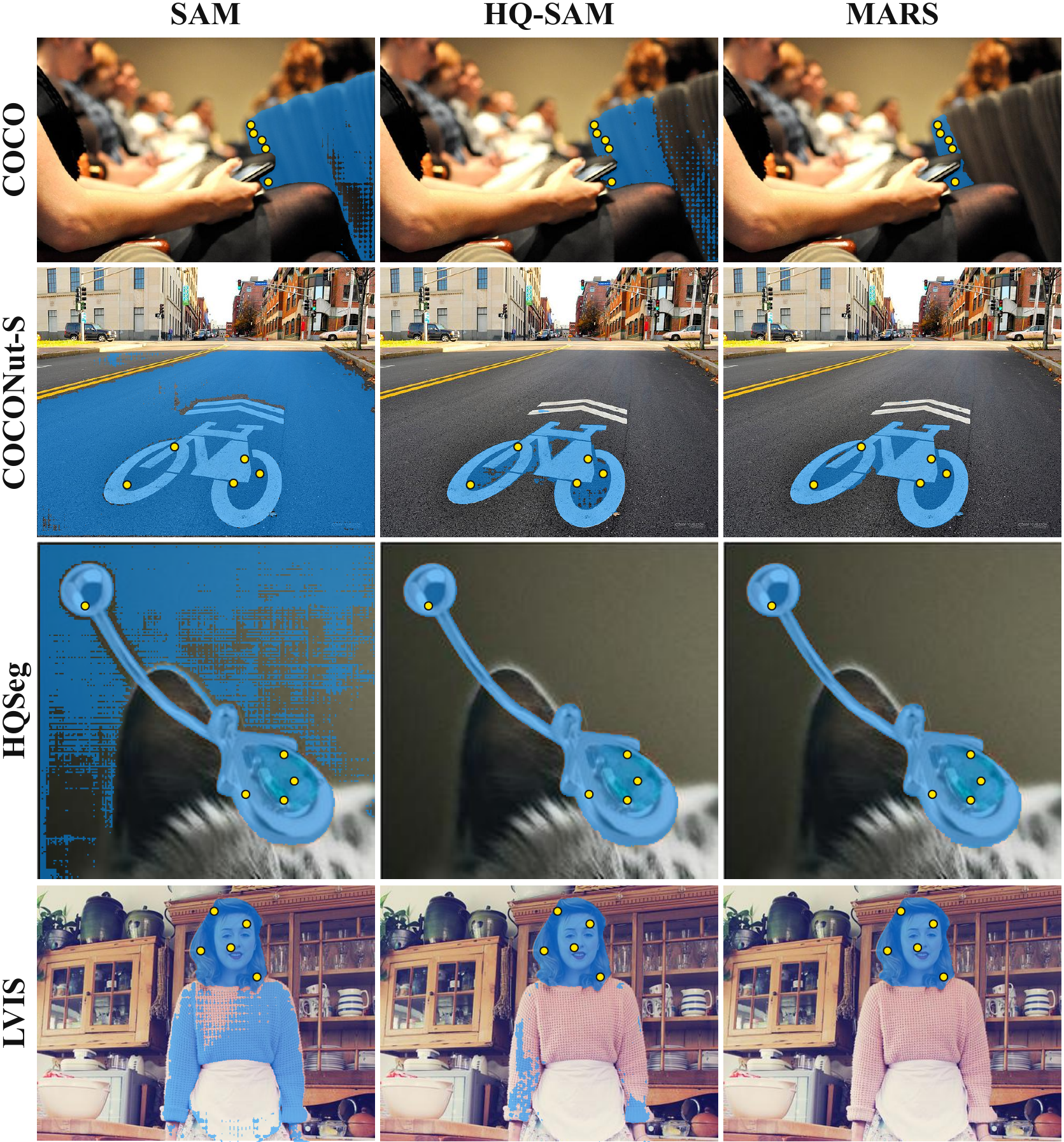} \vspace{-0.6cm}
    \caption{\textbf{Zero-shot qualitative comparison of SAM, HQ-SAM, and MARS.} Yellow dots indicate the 5 positive point prompts.}
    \label{fig:zero_shot}
\end{figure}

\begin{figure*}[t]
    \centering
    \includegraphics[width=\textwidth]{\detokenize{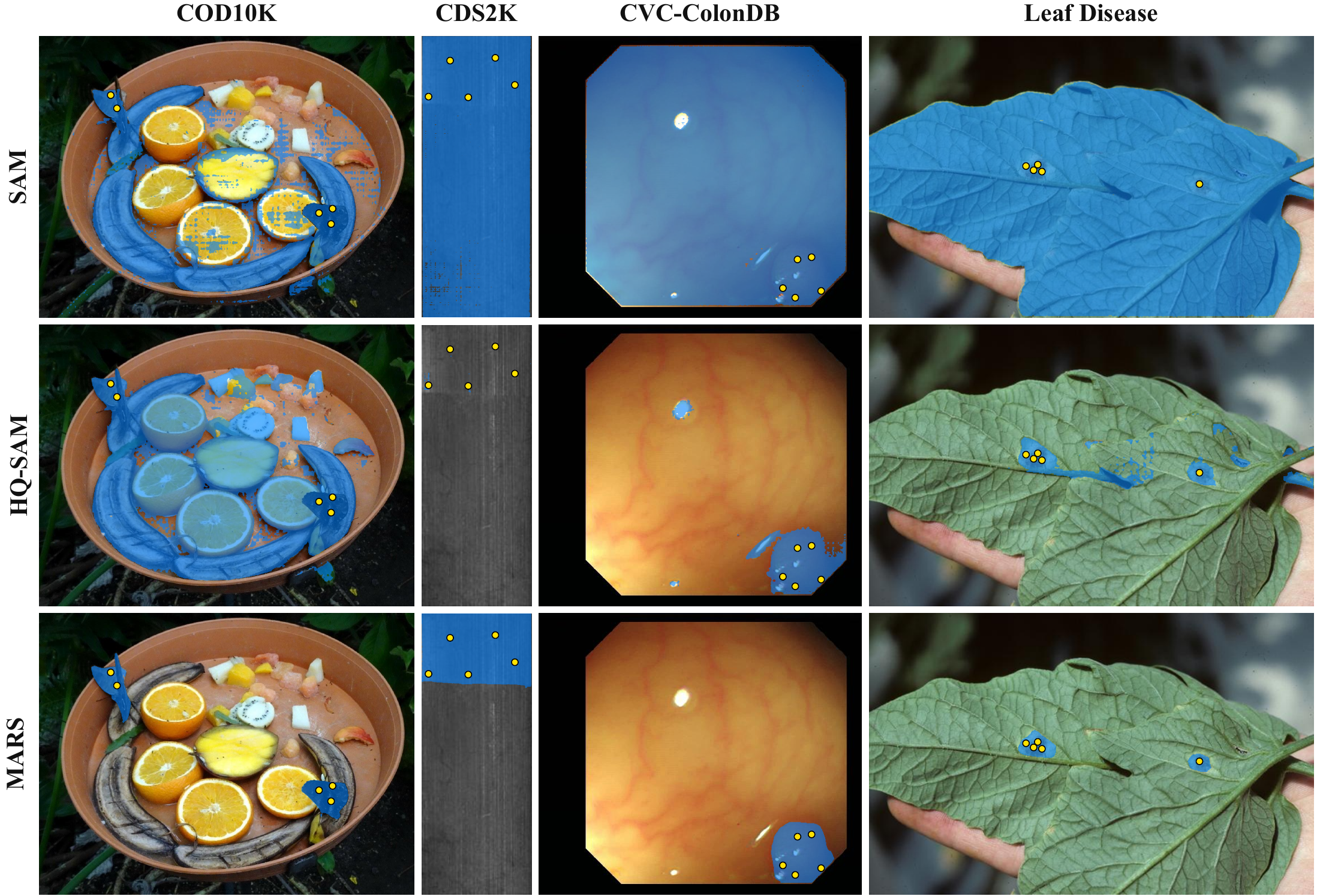}}\vspace{-0.1cm}
    \caption{\textbf{Qualitative results on real-world datasets.} On columns: COD10K, CDS2K, CVC-ColonDB, and Leaf Disease. On rows: SAM, HQ-SAM, and MARS with 5-point prompts.}
    \label{fig:real_world}
\end{figure*}

\subsection{Ablation Studies}

To systematically evaluate the contribution of each design component, we progressively incorporate our proposed components into the original SAM architecture, as summarized in \cref{tab:ablation}. We report mIoU on HQSeg-44K validation dataset using 1, 5, and 100 point prompts, respectively.

\textbf{(a) SAM baseline.} We train the original SAM model on COCONut-S while keeping its pre-trained image encoder frozen, serving as our baseline.

\textbf{(b) Visual prompts.} We first replace SAM's conventional point prompts with our proposed visually grounded prompts. This simple modification brings consistent improvements, particularly with multiple input points, demonstrating the benefit of explicitly incorporating local visual evidence into prompt representations. However, performance remains relatively limited as the number of prompts increases, suggesting that the original SAM decoder still struggles to effectively aggregate prompt information and identify the target.

\textbf{(c) ViT-DPT decoder.} We further replace the original two-way transformer decoder with our ViT-DPT decoder, yielding substantial improvements across all prompt settings. Notably, performance now increases consistently with more input points, indicating that the proposed decoder can better exploit prompt information through direct prompt-image interaction and produce more accurate target representations.

\textbf{(d) MARSET dataset.} Replacing COCONut-S with our MARSET dataset brings further improvements, highlighting the importance of high-quality pixel-level annotations for learning accurate segmentation.

\textbf{(e) Feature fusion.} Finally, incorporating the convolutional feature branch yields additional improvements. By preserving fine-grained spatial details, particularly those associated with thin structures, the convolutional branch provides complementary visual evidence to the SAM features, as previously illustrated in \cref{fig:fusion_feature_comparison}.

\begin{figure*}[t]
    \centering
    \includegraphics[width=\textwidth]{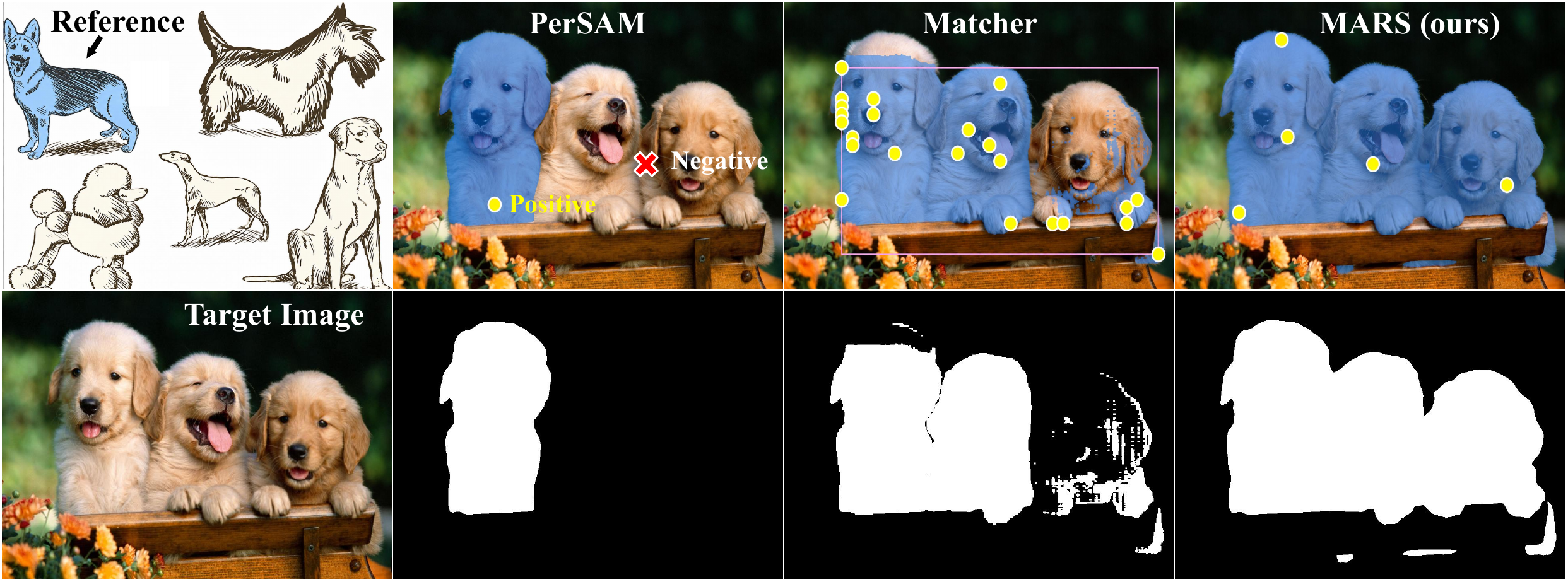}\vspace{-0.1cm}
    \caption{\textbf{Qualitative one-shot results.} Top: prompts generated by each method on the target image and overlay masks. Bottom: binary masks.}
    \label{fig:perseg_qualitative}
\end{figure*}

\subsection{Zero-Shot Benchmark}
\label{sec:zero-shot}

We compare MARS with SAM and HQ-SAM on four benchmarks: COCO 2017, COCONut-S, LVIS-v1, and HQSeg-44K. We evaluate all methods using 1, 5, and 100 randomly sampled foreground point prompts, ensuring that the same prompts are provided to all methods. 
\cref{tab:benchmark} collects the results of this evaluation.

\noindent\textbf{Results.} MARS substantially outperforms SAM and HQ-SAM on COCO 2017, COCONut-S, and LVIS-v1 in most prompt settings and under both metrics. On HQSeg-44K, HQ-SAM is better with 1 and 5 points, as expected since it was trained on this dataset, but MARS surpasses both baselines with 100 points in mIoU and mBIoU. Notably, from 5 to 100 points, SAM and HQ-SAM degrade considerably, whereas MARS keeps improving, which suggests that each additional point supplies complementary visual evidence for target identification. MARS also achieves the highest mBIoU at 100 points on every benchmark with reported results, indicating better capture of fine boundaries under dense prompting. \cref{fig:zero_shot} compares the three methods with 5 positive points.

\begin{table}[t]
\centering
\scriptsize
\setlength{\tabcolsep}{1.6pt}
\renewcommand{\arraystretch}{1.12}
\tablestyle
\caption{\textbf{Cross-domain comparison} of SAM, HQ-SAM and MARS (ours) on four datasets with 5 prompt points per target. Each method reports mIoU and mBIoU (\%, $\uparrow$).}\vspace{-0.3cm}
\label{tab:proposed_domains}
\begin{tabular*}{\columnwidth}{@{\extracolsep{\fill}}ll cc cc cc@{}}
\toprule
 & & \multicolumn{2}{c}{SAM} & \multicolumn{2}{c}{HQ-SAM} & \multicolumn{2}{c}{\textbf{MARS} (ours)} \\
\cmidrule(lr){3-4}\cmidrule(lr){5-6}\cmidrule(lr){7-8}
Dataset & Domain & mIoU$\uparrow$ & mBIoU$\uparrow$ & mIoU$\uparrow$ & mBIoU$\uparrow$ & mIoU$\uparrow$ & mBIoU$\uparrow$ \\
\midrule
COD10K & \textcolor{gray}{Camouflage} & \thirdcell{75.00} & \thirdcell{65.22} & \secondcell{76.95} & \secondcell{67.25} & \firstcell{78.89} & \firstcell{69.52} \\

Leaf disease & \textcolor{gray}{Agriculture} & \thirdcell{40.75} & \thirdcell{24.59} & \secondcell{47.73} & \secondcell{30.09} & \firstcell{51.58} & \firstcell{33.85} \\

CDS2K & \textcolor{gray}{Industrial} & \thirdcell{46.62} & \thirdcell{39.71} & \secondcell{50.84} & \secondcell{42.87} & \firstcell{56.54} & \firstcell{47.71} \\

CVC-ColonDB & \textcolor{gray}{Medical} & \thirdcell{62.78} & \thirdcell{46.99} & \secondcell{68.85} & \secondcell{49.92} & \firstcell{80.56} & \firstcell{61.42} \\
\bottomrule
\end{tabular*}
\end{table}

\subsection{Transfer across Real-World Applications}
\label{sec:proposed_domains}

Motivated by the limitations of SAM documented by \citet{ji2024segment}, we examine whether MARS improves upon SAM and HQ-SAM in real-world applications. We select one benchmark per domain: COD10K~\citep{fan2020camouflaged} for camouflaged objects in natural images, Leaf Disease~\citep{alam2021leaf} for agricultural imagery, CDS2K~\citep{fan2023advances} for concealed defects in manufacturing, and CVC-ColonDB~\citep{bernal2012towards} for polyp segmentation in endoscopic images. All methods use 5 prompt points per target.

\noindent\textbf{Results.} As shown in \cref{tab:proposed_domains}, MARS achieves the best mIoU and mBIoU on all four datasets, with the largest gains on CVC-ColonDB (80.56 vs.\ 68.85 mIoU for HQ-SAM). A common challenge across these domains is that targets are visually similar to their surroundings: camouflaged objects blend into the background, leaf lesions lack clear boundaries against healthy tissue, industrial defects appear only as subtle texture variations, and polyps have low contrast against the colonic mucosa. By matching the appearance of the prompted points against features across the image, MARS can delineate such targets more reliably than methods that rely on positional prompts alone.

\begin{table}[t]
\centering
\small
\setlength{\tabcolsep}{4pt}
\renewcommand{\arraystretch}{1.15}
\tablestyle
\caption{\textbf{One-shot comparison on PerSeg.} The average runtime and peak GPU memory usage are measured on an RTX3080 GPU over the whole dataset.}\vspace{-0.3cm}
\label{tab:perseg}
\begin{tabular*}{\columnwidth}{@{\extracolsep{\fill}}lcccc@{}}
\toprule
Method & mIoU$\uparrow$ & mBIoU$\uparrow$ & Time (s)$\downarrow$ & Mem.\ (GB)$\downarrow$ \\
\midrule
PerSAM~\citep{zhang2024personalize} & \thirdcell{88.30} & \thirdcell{70.49} & \firstcell{6.51} & \firstcell{2.11} \\
Matcher~\citep{liu2024matcher} & \secondcell{90.64} & \secondcell{73.71} & \thirdcell{12.81} & \thirdcell{3.68} \\
\rowcolor{oursrow}\textbf{MARS} (ours) & \firstcell{93.26} & \firstcell{81.28} & \secondcell{6.79} & \secondcell{3.33} \\
\bottomrule
\end{tabular*}
\end{table}

\subsection{One-Shot Segmentation Comparison}
\label{sec:proposed_reference}

We compare MARS with PerSAM~\citep{zhang2024personalize} and Matcher~\citep{liu2024matcher} on PerSeg~\citep{zhang2024personalize} in the one-shot setting, given a reference image with its mask and a query image of the same object. For MARS, we match masked reference features against query features to generate $K=5$ positive points that jointly predict the query mask (details in the supplementary material).

\noindent\textbf{Results.} As shown in \cref{tab:perseg}, MARS achieves the best performance on PerSeg, with 93.26 mIoU and 81.28 mBIoU. The gain is larger in boundary IoU than in mask IoU, indicating better alignment with object contours. MARS runs at a time comparable to PerSAM (6.79s vs.\ 6.51s) and is faster and lighter than Matcher, though it uses more memory than PerSAM (3.33 vs.\ 2.11 GB). \cref{fig:perseg_qualitative} shows that PerSAM produces incomplete masks, while Matcher separates the object less accurately and responds to the background.

%% file: sec/5_conclusion.tex
\section{Conclusion}

We presented MARS, a promptable segmentation model that recasts point-prompted segmentation as correspondence matching. Each positive point is turned into a visual prompt that pairs its position with the image feature sampled there, so the prompt carries the target's appearance as well as its location. A joint ViT-DPT decoder matches these prompts against the whole image, and a feature-fusion branch preserves thin structures. Trained on MARSET, a new high-resolution dataset with pixel-accurate masks, MARS outperforms SAM and HQ-SAM on standard benchmarks in most settings, keeps improving as prompts are added where both baselines degrade, and transfers to specialized domains and one-shot segmentation.

\par\vspace*{\fill}
{\centering\rawlogo[width=0.7\linewidth]{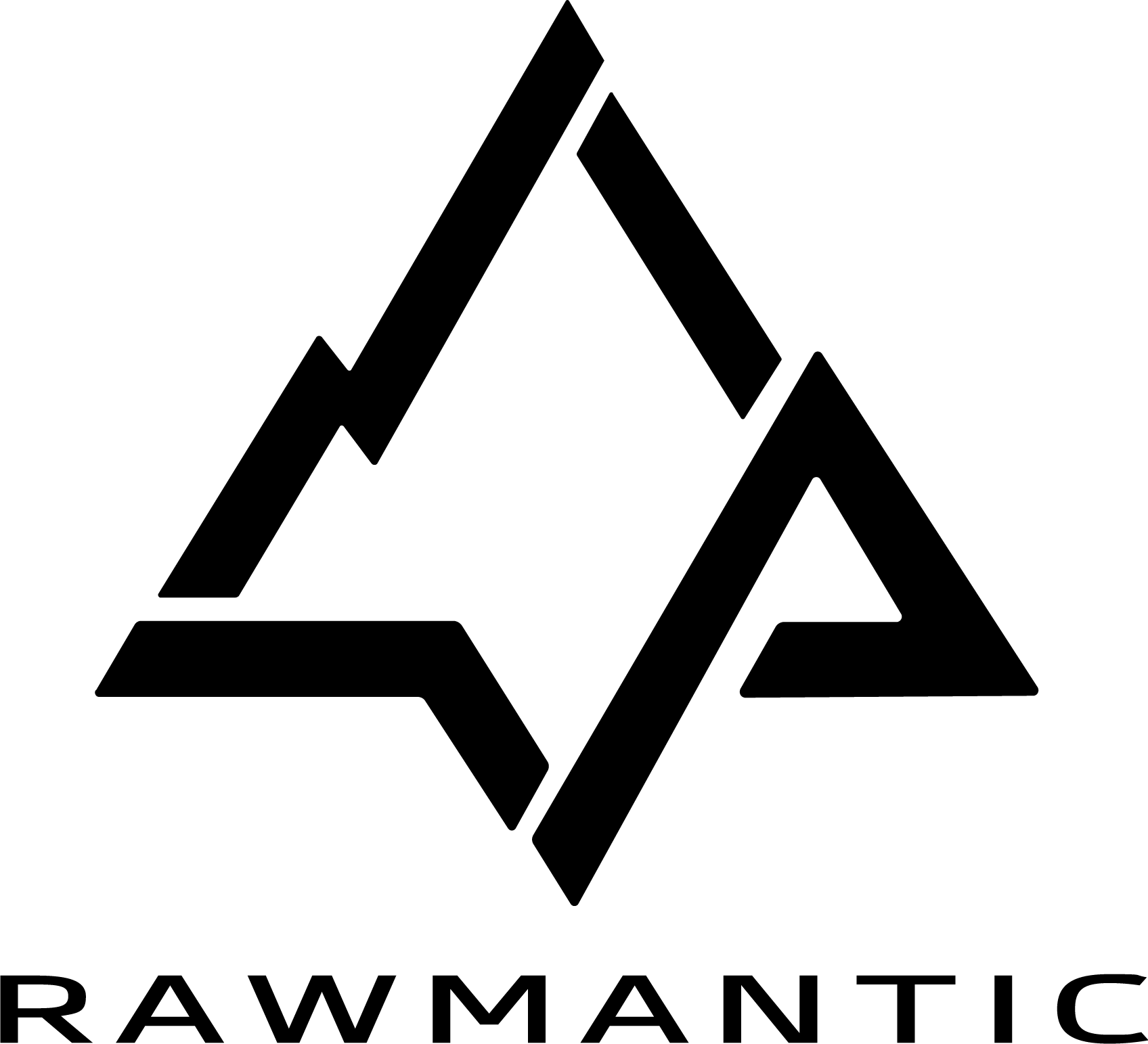}\par}
\vspace*{\fill}

%% file: sec/X_suppl.tex
\beginsupplementary
\raggedbottom
\setcounter{section}{0}
\renewcommand{\thesection}{\Alph{section}}

\renewcommand{\theHsection}{supp.\Alph{section}}
\setcounter{equation}{0}
\renewcommand{\theequation}{S\arabic{equation}}
\renewcommand{\theHequation}{supp.\arabic{equation}}
\setcounter{table}{0}
\renewcommand{\thetable}{S\arabic{table}}
\renewcommand{\theHtable}{supp.\arabic{table}}
\setcounter{figure}{0}
\renewcommand{\thefigure}{S\arabic{figure}}
\renewcommand{\theHfigure}{supp.\arabic{figure}}

\section{Impact of Noisy Training Data}
\label{sec:supp_training_data_quality}

\paragraph{Comparison protocol}
We examine how training supervision relates to errors in mask topology and foreground coverage. Figure~\ref{fig:supp_training_data_quality} compares the qualitative results of two models trained using a medium-quality dataset and a high-quality dataset, respectively. Column~(c) is model (c) in Table 2 in main paper, while column~(d) is model (d).

\paragraph{Hole filling and missing foreground}
Imperfect masks provide incorrect pixel-level learning targets: labeling an interior opening as foreground encourages hole filling. Comparing (c) and (d), the leash and railing examples show (c) incorrectly filling background openings between foreground structures. The egret example also shows missing thin leg regions in (c). MARSET training in (d) better preserves these openings and recovers more of the thin foreground. These failures illustrate how a model trained with dirty dataset can learn an incorrect foreground topology or fail to segment valid object parts.

\noindent\begin{minipage}{\textwidth}
    \vspace*{10pt}
    \centering
    \includegraphics[width=\textwidth]{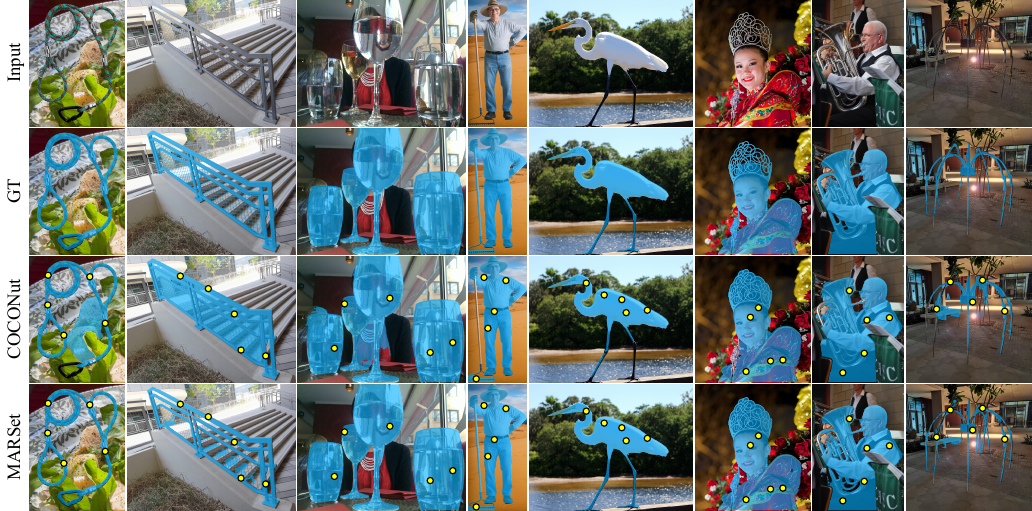}
    \captionof{figure}{\textbf{Impact of noisy training data.} }
    \label{fig:supp_training_data_quality}
\end{minipage}

\section{Implementation and Evaluation Details}
\label{sec:supp_implementation}

This section expands the training configuration and positive-point sampling described in the experimental setup of the main paper. In standard promptable segmentation, positive points are sampled from the ground-truth target mask of the current image. In the one-shot setting of Sec.~\ref{sec:supp_oneshot}, query prompts are instead generated by cross-image matching using only a reference mask.

\subsection{Training Configuration}
\label{sec:supp_training}

The base training recipe freezes the pretrained SAM ViT-H image encoder and optimizes the remaining trainable modules. The learning rate follows a linear warm-up over 25 optimizer updates and then a cosine decay.

Given predicted logits $z$ and binary labels $y$, the loss is the equally weighted sum of binary cross-entropy (BCE) and Dice loss. BCE is averaged over pixels. Dice loss is computed per mask and then averaged over the batch. For a mask with $N$ pixels and $p_i=\sigma(z_i)$,
\begin{align}
    \mathcal{L} &= \mathcal{L}_{\mathrm{BCE}}+\mathcal{L}_{\mathrm{Dice}}, \\
    \mathcal{L}_{\mathrm{BCE}} &=-\frac{1}{N}\sum_{i=1}^{N}
    \bigl[y_i\log p_i+(1-y_i)\log(1-p_i)\bigr], \\
    \mathcal{L}_{\mathrm{Dice}} &=1-
    \frac{2\sum_i p_i y_i+1}{\sum_i p_i+\sum_i y_i+1}.
\end{align}

\paragraph{Training preprocessing}
During training, we apply a single random crop to each image. The crop width and height are independently sampled between 25\% and 100\% of the corresponding image dimensions, and the crop is placed uniformly at random within the image. The same crop is applied to the RGB image and mask, and both are directly resized to $1024\times1024$, using bilinear interpolation for RGB and nearest-neighbor interpolation for the binary mask. After resizing to $1024 \times 1024$, we discard samples whose
target foreground occupies less than $0.1\%$ of the image.
Point prompts are then sampled from the remaining foreground.

\subsection{Positive-Point Sampling}
\label{sec:supp_point_sampling}

\paragraph{Foreground candidates}
All sampled points lie in the foreground of the transformed mask. We first use a Euclidean distance transform to retain foreground pixels at least 8 input-canvas pixels from the background. If this interior set is empty, we fall back to all foreground pixels, allowing thin or small targets to remain eligible.

\paragraph{Center-weighted selection}
For a candidate set $R$, let $\mu_R$ be its mean coordinate and $s_R$ the median of its nonzero distances to $\mu_R$, lower-bounded by 1. We draw a foreground coordinate $u\in R$ with probability
\begin{equation}
    \Pr(u\mid R)=
    \frac{\exp\!\left(-\|u-\mu_R\|_2^2/s_R^2\right)}
    {\sum_{v\in R}\exp\!\left(-\|v-\mu_R\|_2^2/s_R^2\right)}.
    \label{eq:supp_center_sampling}
\end{equation}
This favors central foreground pixels without assuming that the geometric centroid lies inside a target with holes or disconnected components. A set with coincident coordinates uses uniform selection.

\paragraph{Prompts sampling}
During training, we uniformly sample the number of point prompts $K \in \{1,\ldots,10\}$ for each minibatch and independently select foreground points for each target. We use center-weighted sampling for a single point and spatially separated random sampling for two points. For $K \geq 3$, we partition the target bounding box into a regular grid and sample points from nonempty cells in random order, using center-weighted selection within each cell to encourage spatial coverage. A minimum spacing of $8$ pixels is preferred and relaxed for small targets.

\subsection{Feature Fusion Architecture}
\label{sec:supp_fusion_architecture}

\begin{figure*}[t]
    \centering
    \includegraphics[width=\textwidth]{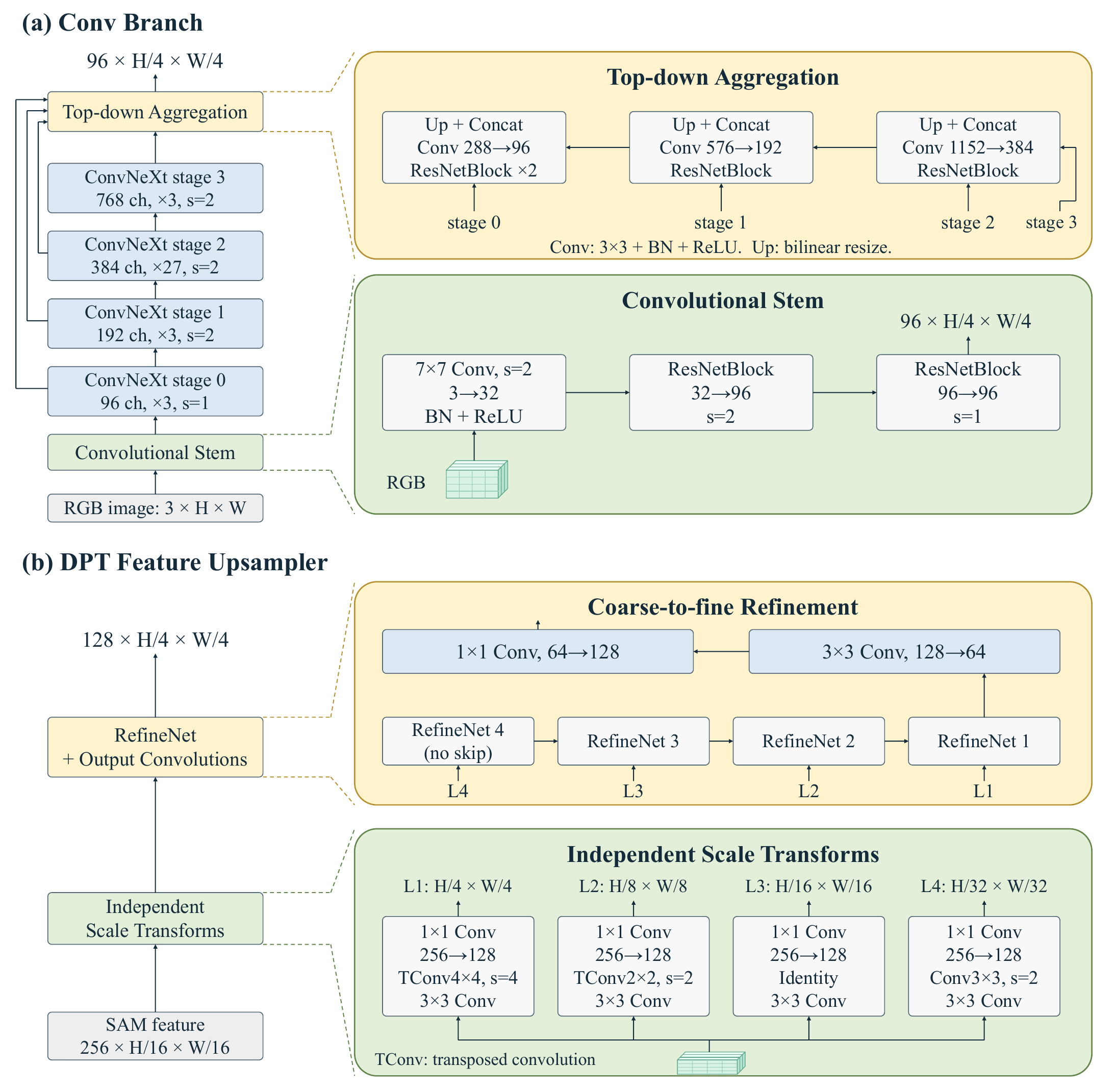}
    \caption{\textbf{Feature branch architectures.}
    (a) Conv Branch. (b) DPT Feature Upsampler. Dashed lines indicate module expansions.}
    \label{fig:supp_fusion_branches}
\end{figure*}

The outputs of the two branches in Fig.~\ref{fig:supp_fusion_branches} are concatenated and fused by two $3\times3$ convolutions ($224\rightarrow128\rightarrow128$), with batch normalization and ReLU after the first, to form the fused feature map $F$.

A $4\times4$ convolution with stride 4 projects $F$ into 1024-dimensional image content tokens. Visual prompt features are bilinearly sampled from $F$ \emph{before} this projection and mapped to 1024 dimensions by a separate bias-free linear layer. The two projections use independent parameters. 

\section{One-Shot Prompt Generation}
\label{sec:supp_oneshot}

Given a reference image $I_r$, its binary target mask $M_r$, and a query image $I_q$, we first compute cross-image correspondences with a frozen DINOv2 ViT-L/14 encoder. Matching candidates are converted into up to five positive points. MARS then processes these points jointly on the query image to predict one target mask. DINOv2 supplies the cross-image prompt generator; query-image segmentation uses the trained MARS model.

\subsection{Feature Matching and Candidate Regions}
\label{sec:supp_matching}

\paragraph{Feature extraction}
We resize the reference and query images to $518\times518$, standardize their RGB channels using the ImageNet mean and standard deviation, and encode them with a frozen DINOv2 ViT-L/14. We extract patch features after the final Transformer block and before the final LayerNorm, obtaining a $37\times37$ grid of 1024-dimensional descriptors for each image. All descriptors are $\ell_2$-normalized. To select reference foreground descriptors, we resize the reference mask to $518\times518$ using nearest-neighbor interpolation and then to the feature resolution using bilinear interpolation, retaining locations with positive values. We denote the selected reference descriptors by $\{r_a\}_{a=1}^{N_r}$ and all query descriptors by $\{q_b\}_{b=1}^{N_q}$.

\paragraph{Correspondence matching}

We identify candidate foreground locations by aggregating reference-to-query matching support. For each query location $b$, we count the reference descriptors whose similarity scores exceed $\tau$ and retain locations supported by at least $m$ reference descriptors:
\begin{equation}
    n_b = \sum_{a=1}^{N_r} \mathbf{1}[S_{ab} > \tau],
    \qquad
    \mathcal{C} = \{b \mid n_b \geq m\}.
    \label{eq:supp_candidates}
\end{equation}
We set $m=10$ to require support from multiple reference foreground descriptors rather than an isolated match. The resulting candidate set $\mathcal{C}$ is spatially partitioned to obtain up to $K=5$ positive point prompts, as described in Sec.~\ref{sec:supp_partition}.

\paragraph{Candidate region construction}
We identify candidate foreground locations by aggregating
reference-to-query matching support. For each query location $b$,
we count the reference descriptors whose similarity scores
exceed $\tau$ and retain locations supported by at least $m$
reference descriptors:
\begin{equation}
    n_b = \sum_{a=1}^{N_r} \mathbf{1}[S_{ab} > \tau],
    \qquad
    \mathcal{C} = \{b \mid n_b \geq m\}.
    \label{eq:supp_candidates}
\end{equation}
We set $m=5$ to require support from multiple reference
foreground descriptors rather than an isolated match.
The resulting candidate set $\mathcal{C}$ is spatially
partitioned to obtain up to $K=5$ positive point prompts,
as described in Sec.~\ref{sec:supp_partition}.

\subsection{Spatial Partitioning and Joint Prediction}
\label{sec:supp_partition}

To distribute prompts across the candidate region, we apply $k$-means clustering to the two-dimensional spatial coordinates of the candidate locations, using $K=\min(5,|\mathcal{C}|)$ clusters. For each cluster, we select the candidate location nearest to its centroid as a positive point prompt. This selection ensures that each prompt lies within the
candidate region while representing a distinct spatial group.

The selected patch centers are mapped to the original query-image coordinates and subsequently transformed to the MARS input coordinate system. All selected points are jointly provided as positive prompts to MARS to predict a single query mask. When the candidate set is empty, we return an empty mask.

In details, We use $k$-means++ initialization with a fixed random seed of 0 and a single initialization, with at most 100 iterations and a convergence tolerance of $0.01$.

\section{MARSET Dataset}
\label{sec:supp_marset}

\subsection{Construction and Annotations}
MARSET is a synthetic dataset for promptable segmentation and correspondence-based visual matching. UE artists arrange high-fidelity 3D assets into diverse scenes, and Unreal Engine renders RGB images with aligned pixel-level labels derived from the asset identifiers. These label maps provide dense supervision for multiple objects within each image. Images retain a native resolution of $1080\times1920$ to capture scene appearance, small objects, and fine structures.

\paragraph{Scene variety}
The selected images cover commercial, residential, and public spaces, including shops, restaurants, studios, homes, courtyards, rooftop gardens, and an airport. They illustrate variations in viewpoint, illumination, object scale, and occlusion.

\subsection{Qualitative Gallery}
\begin{figure}[ht]
    \centering
    \includegraphics[width=\textwidth,height=0.92\textheight,keepaspectratio]{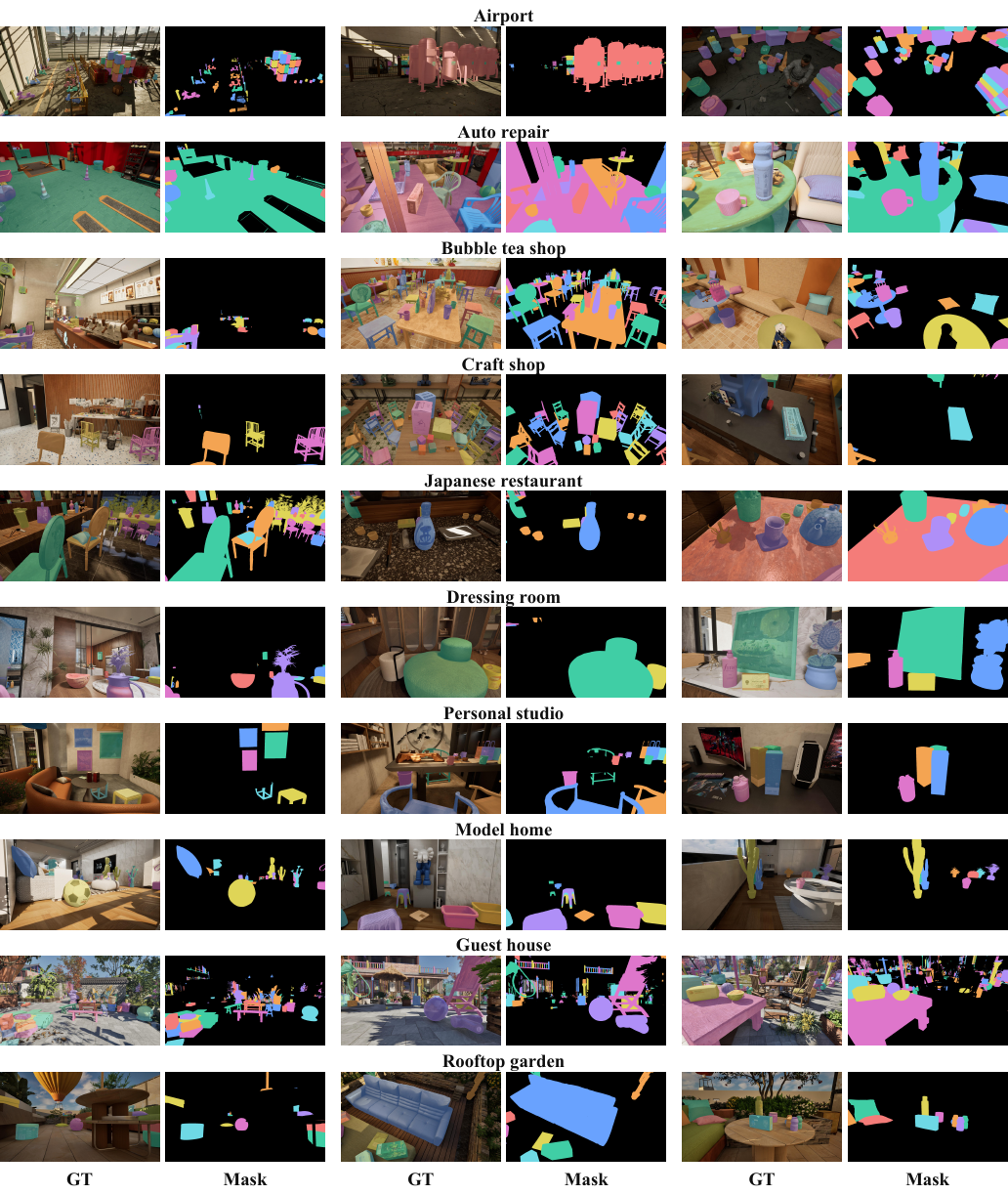}
    \caption{\textbf{MARSET: ten scenes with three examples per scene.}Each row shows three views of the scene named above it. GT overlays ground-truth masks on RGB images; Mask shows instance colors against a black background.}
    \label{fig:supp_marset_01}
\end{figure}

Figure~\ref{fig:supp_marset_01} illustrates the high quality of MARSET mask annotations: they capture fine object structures, preserve interior holes, and closely align with object boundaries.
\clearpage

\clearpage

\section{Decoder Capacity Control}
\label{sec:supp_decoder_capacity}

To examine whether a larger parameter budget alone explains the gains of our decoder, we construct a capacity-matched SAM control with 24 two-way Transformer blocks, a channel dimension of 736, and an MLP hidden dimension of 6048. The SAM control uses a shared bias-free projection for content, positional, and visual-prompt features, which maps $256\!\rightarrow\!736$ channels for SAM. We count trainable decoder parameters, including the input projection and supervised output heads, but exclude the frozen encoders. The two budgets differ by less than $0.07\%$. Other configurations are the same as (b) in Table 2 in main paper. 

As shown in Table~\ref{tab:supp_decoder_capacity}, increasing decoder capacity improves visual-prompt SAM with 1 and 5 points, but leads to substantial degradation with 100 points. This suggests that scaling the two-way Transformer alone is insufficient to exploit additional visual prompts, reflecting limitations of its mask-token-based readout in consolidating a large set of prompt cues into a discriminative target representation. By contrast, ViT-DPT, with a comparable parameter budget and depth, integrates image and prompt tokens through joint self-attention and reconstructs dense masks from image features extracted at multiple depths. This formulation enables prompt information to be incorporated into spatial image representations, rather than relying on a small set of mask tokens to generate mask prediction weights. Accordingly, its mIoU increases from 65.75\% to 82.30\% and 84.85\% with 1, 5, and 100 points, respectively. These findings suggest that the gains of ViT--DPT extend beyond increased parameter capacity and are consistent with more effective integration of additional prompt information.

\begin{table}[h]
    \centering
    \small
    \setlength{\tabcolsep}{3pt}
    \begin{tabular}{@{}lccccc@{}}
        \hline
        Model & Blocks & Params (M) & \multicolumn{3}{c}{mIoU (\%) $\uparrow$} \\
        & & & 1 pt & 5 pts & 100 pts \\
        \hline
        (b) +Visual prompt & 2 & 4.06 & 56.87 & 74.70 & 70.25 \\
        SAM (widened) & 24 & 321.17 & \textbf{66.45} & 79.88 & 31.41 \\
        (c) +ViT-DPT dec. & 24 & 320.97 & 65.75 & \textbf{82.30} & \textbf{84.85} \\
        \hline
    \end{tabular}
    \caption{\textbf{Decoder capacity control on HQSeg-44K evaluation set.}}
    \label{tab:supp_decoder_capacity}
\end{table}

\section{Exploration with Text Prompts}
\label{sec:supp_text_prompts}

We explore natural-language descriptions as an input interface to MARS by converting text into positive point prompts. The existing segmentation model receives the image and the resulting spatial prompts, while a separate prompt generator interprets the text. 

Given an image $I$ and a textual description $t$, we first obtain an initial set of grounding points $\mathcal{P}_0$ using WeVisOne-VL-4B. To provide additional spatial support, a vision-language model generates descriptions of visible target regions conditioned on $I$ and $t$. WeVisOne grounds these descriptions into candidate points, which we retain only if they lie within the corresponding predicted region boxes and satisfy a minimum separation from previously accepted points. We combine the retained candidates $\mathcal{P}_{\mathrm{add}}$ with the initial set to form $\mathcal{P}=\mathcal{P}_0\cup\mathcal{P}_{\mathrm{add}}$. All points receive positive labels and jointly condition the MARS decoder to produce the mask $\widehat{M}=f_{\theta}(I,\mathcal{P})$.

\begin{figure}[h]
    \centering
    \includegraphics[width=0.65\linewidth]{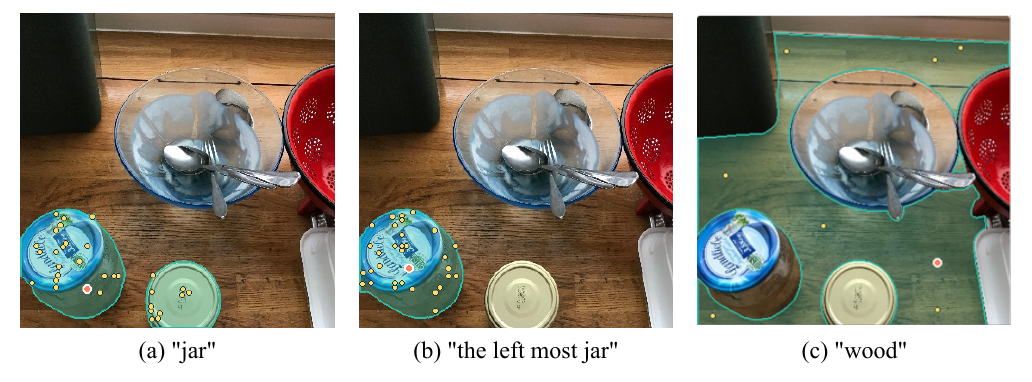}
    \caption{\textbf{Qualitative exploration with text prompts.}
    Colored overlays show the predicted masks, and dots mark the generated positive point prompts.
    The examples illustrate category-level selection, spatially qualified object selection, and selection by material.}
    \label{fig:supp_text_prompts}
\end{figure}

Figure~\ref{fig:supp_text_prompts} shows three user-supplied results from a tabletop scene. The category description ``jar'' selects multiple jar regions, whereas ``the left most jar'' focuses on the leftmost jar. The material description ``wood'' targets the wooden surface. These examples illustrate how changing the description changes the spatial prompts and the resulting segmentation.

\noindent\begin{minipage}{\textwidth}
\section{Additional Qualitative Results}
\subsection{Zero-Shot Benchmark}
\label{sec:supp_zero_shot}

We provide additional qualitative comparisons for the zero-shot benchmark in the main paper. Figures~\ref{fig:supp_zero_shot_coco}--\ref{fig:supp_zero_shot_hqseg} show six selected targets each from COCO 2017, COCONut-S, LVIS-v1, and HQSeg-44K, respectively. Each target uses the same five foreground point prompts for SAM, HQ-SAM, and MARS. Columns show the input image, ground-truth overlay, and the three model predictions. Bright blue overlays indicate masks, and yellow circles with black outlines mark positive point prompts. All rows in the COCO 2017, LVIS-v1, and HQSeg-44K figures use crops determined by the ground-truth target, with the same crop shared by all five columns in each row. Predictions are clipped to the displayed field of view. 

\vspace{10pt}
    \centering
    \includegraphics[width=\textwidth]{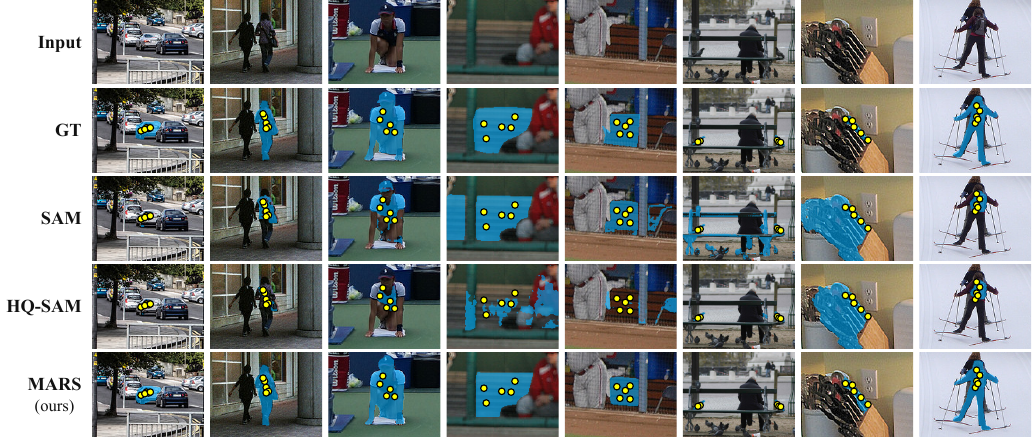}
    \captionof{figure}{\textbf{Additional qualitative results on COCO-2017.}}
    \label{fig:supp_zero_shot_coco}
\end{minipage}
\par\addvspace{10pt}

\noindent\begin{minipage}{\textwidth}
    \centering
    \includegraphics[width=\textwidth]{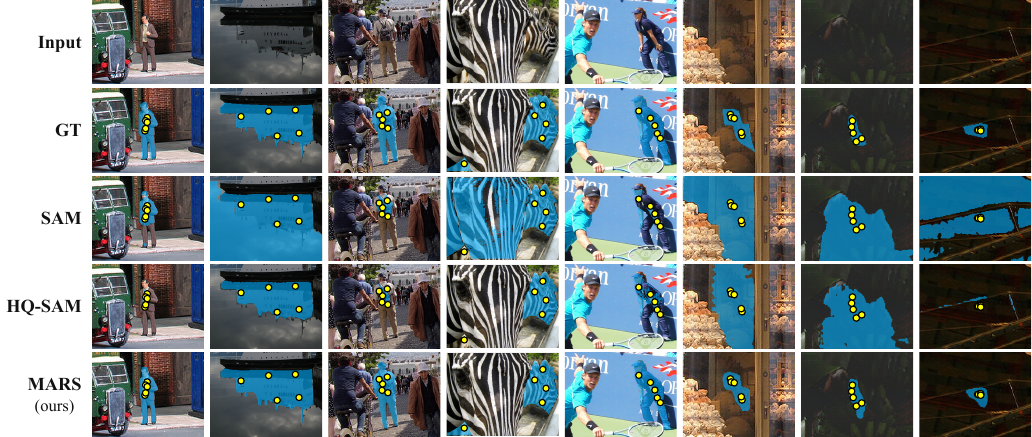}
    \captionof{figure}{\textbf{Additional qualitative results on COCONut-S.}}
    \label{fig:supp_zero_shot_coconut}
\end{minipage}
\par\addvspace{10pt}

\noindent\begin{minipage}{\textwidth}
    \centering
    \includegraphics[width=\textwidth]{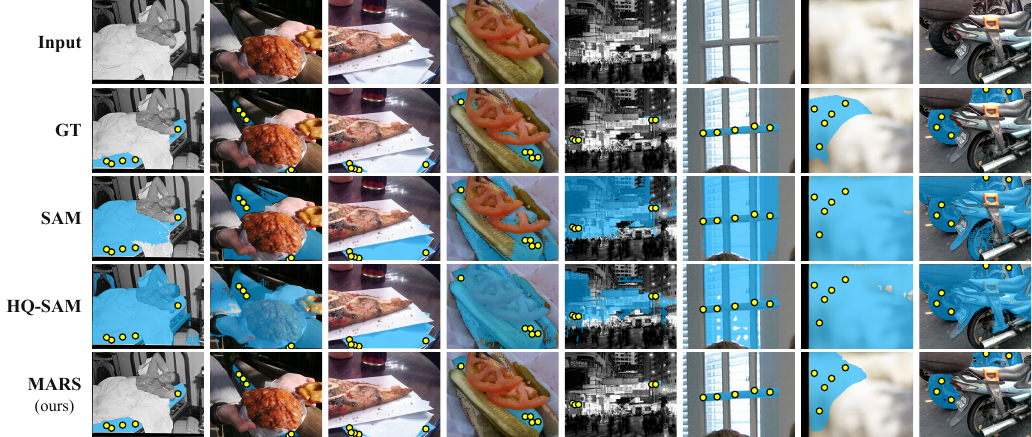}
    \captionof{figure}{\textbf{Additional qualitative results on LVIS-v1.}}
    \label{fig:supp_zero_shot_lvis}
\end{minipage}
\par\addvspace{10pt}

\noindent\begin{minipage}{\textwidth}
    \centering
    \includegraphics[width=\textwidth]{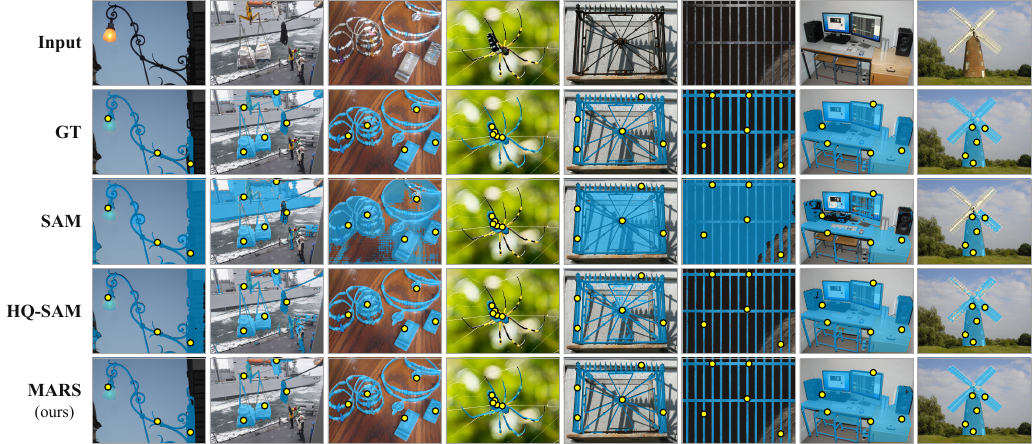}
    \captionof{figure}{\textbf{Additional qualitative results on HQSeg-44K.}}
    \label{fig:supp_zero_shot_hqseg}
\end{minipage}
\par\addvspace{10pt}

\subsection{Transfer across Real-World Applications}
\label{sec:supp_real_app}

\begin{figure*}[p]
    \centering
    \includegraphics[width=\textwidth,height=0.84\textheight,keepaspectratio]{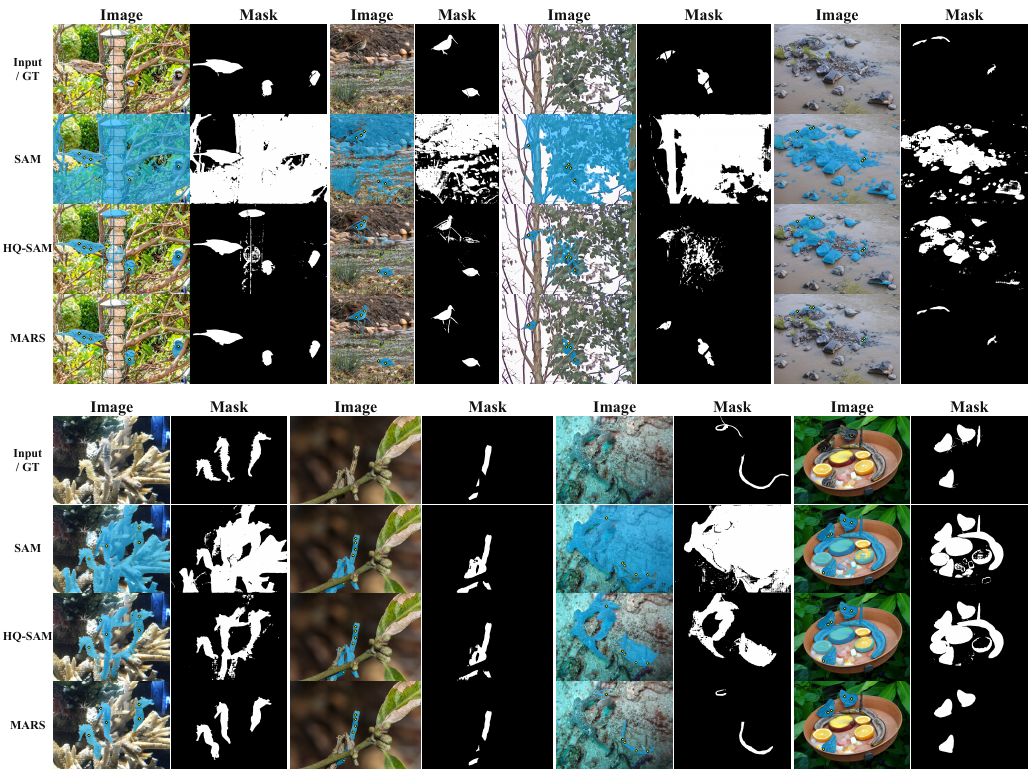}
    \caption{\textbf{Qualitative transfer to camouflaged object segmentation on COD10K.}}
    \label{fig:supp_real_app_cod10k}
\end{figure*}

\begin{figure*}[p]
    \centering
    \includegraphics[width=\textwidth,height=0.84\textheight,keepaspectratio]{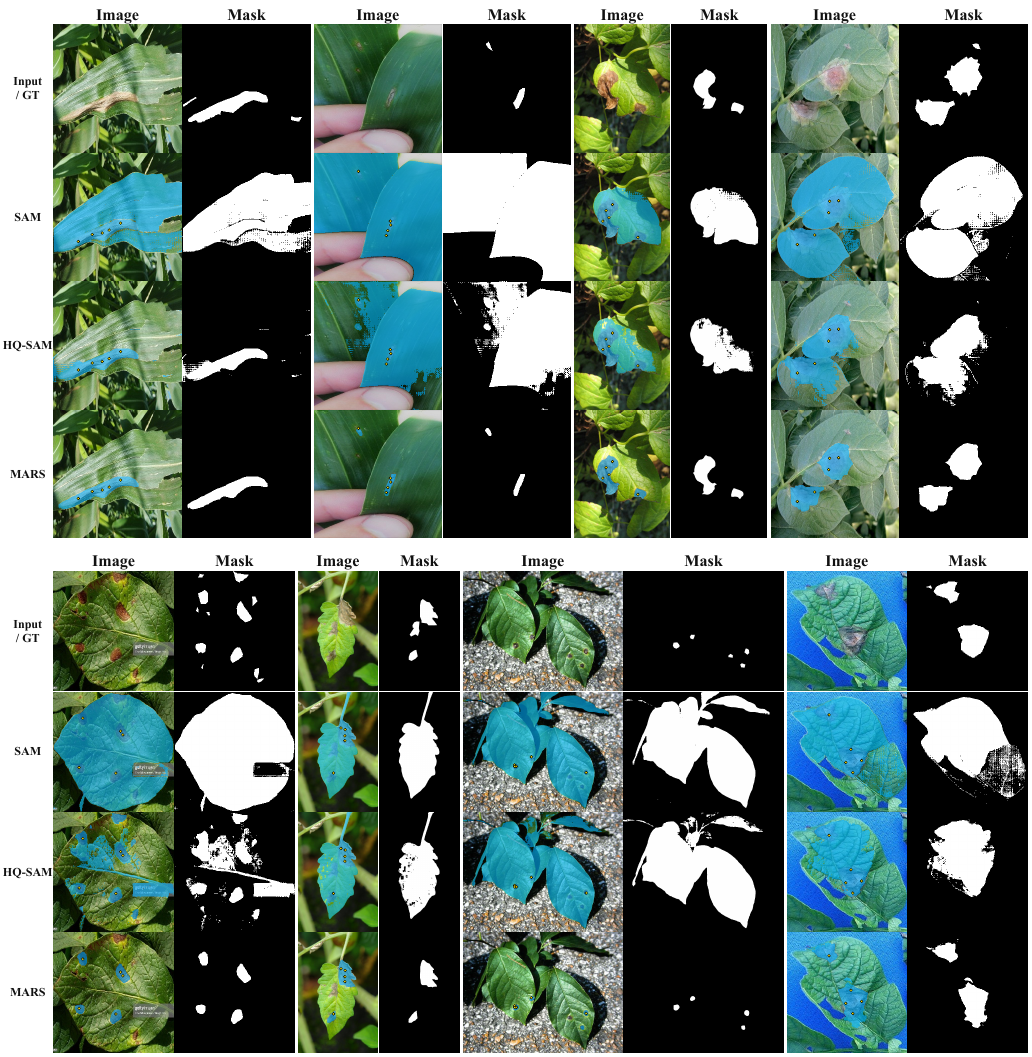}
    \caption{\textbf{Qualitative transfer to leaf lesion segmentation on Leaf Disease.}}
    \label{fig:supp_real_app_leaf_disease}
\end{figure*}

\begin{figure*}[p]
    \centering
    \includegraphics[width=\textwidth,height=0.84\textheight,keepaspectratio]{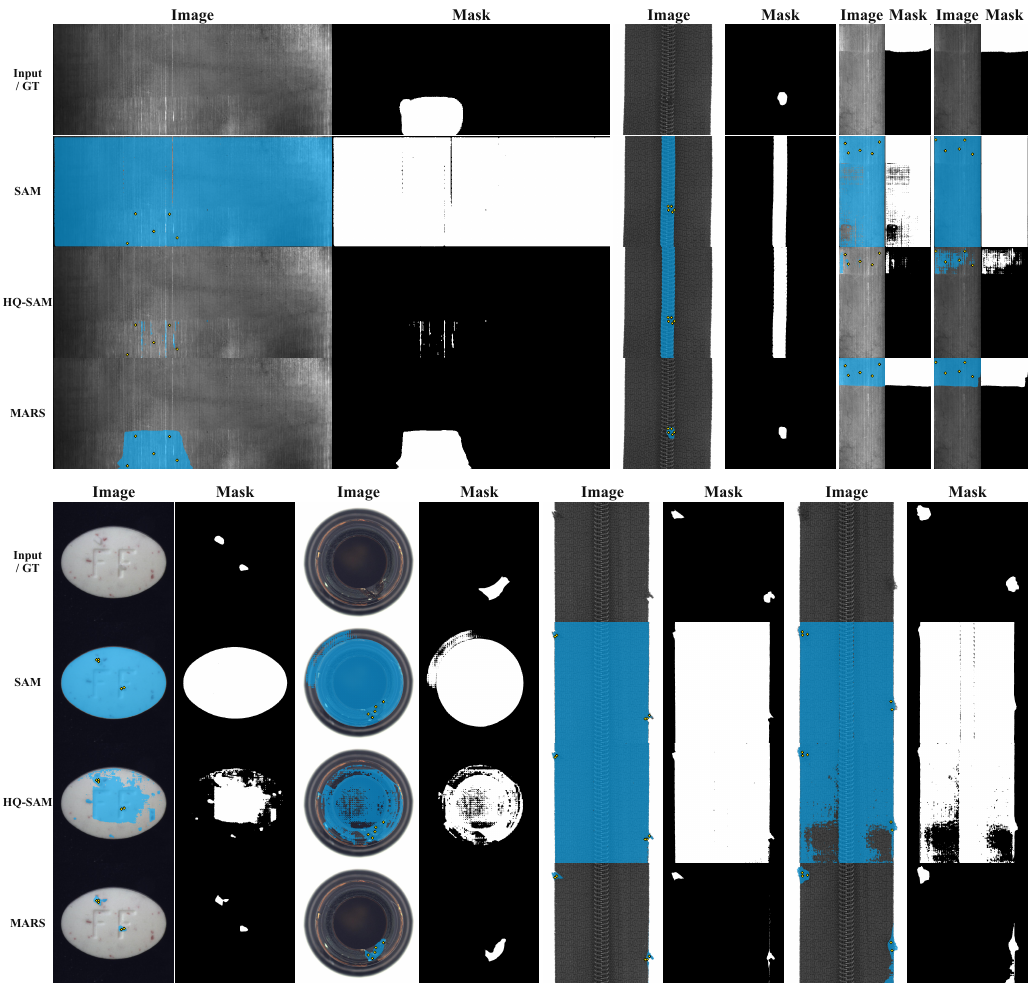}
    \caption{\textbf{Qualitative transfer to concealed industrial defect segmentation on CDS2K.}}
    \label{fig:supp_real_app_cds2k}
\end{figure*}

\begin{figure*}[p]
    \centering
    \includegraphics[width=\textwidth,height=0.84\textheight,keepaspectratio]{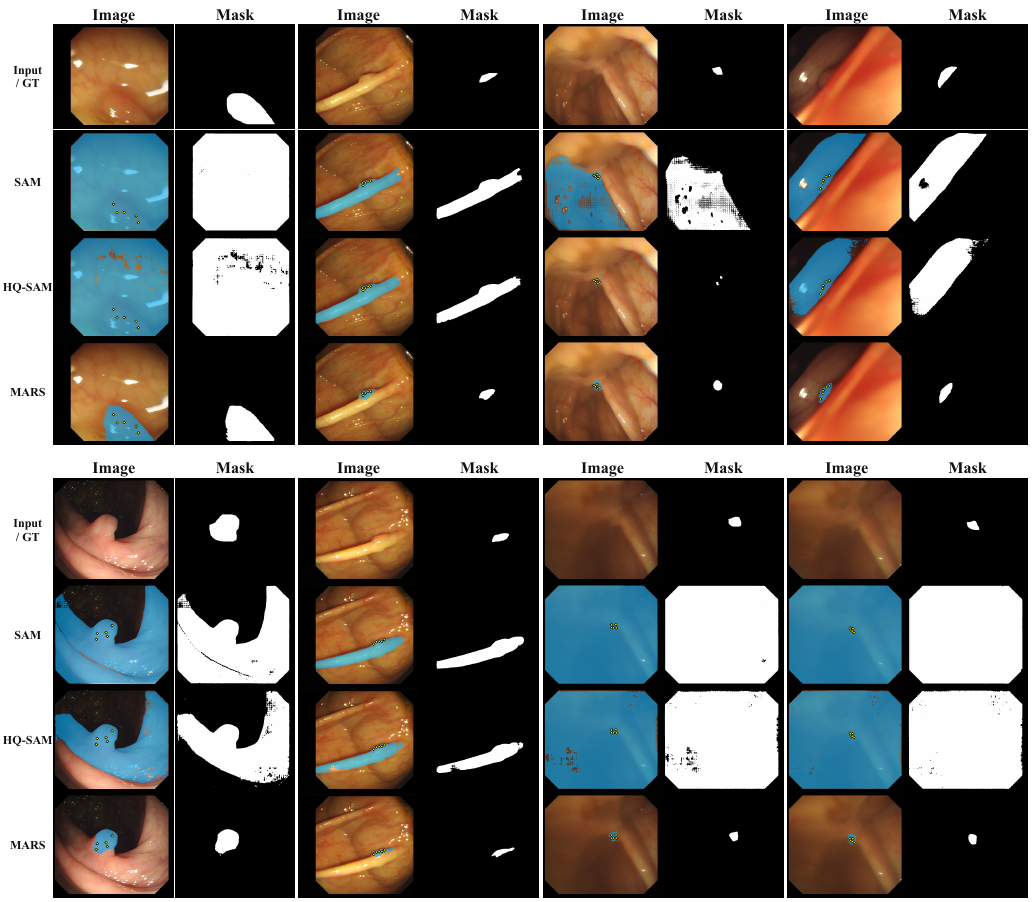}
    \caption{\textbf{Qualitative transfer to colorectal polyp segmentation on CVC-ColonDB.}}
    \label{fig:supp_real_app_cvc_colondb}
\end{figure*}

We supplement the real-world application transfer experiment in the main paper with additional qualitative comparisons. Figures~\ref{fig:supp_real_app_cod10k}, \ref{fig:supp_real_app_leaf_disease}, \ref{fig:supp_real_app_cds2k}, and~\ref{fig:supp_real_app_cvc_colondb} show camouflaged objects in COD10K, leaf lesions in Leaf Disease, concealed industrial defects in CDS2K, and colorectal polyps in CVC-ColonDB, respectively. 

In these examples, the targets resemble their surroundings or occupy small image regions. MARS more closely follows the annotated target regions, whereas the baseline masks sometimes include surrounding structures or omit parts of the target. Columns show the input image, ground-truth overlay, and predictions by SAM, HQ-SAM, and MARS. Blue overlays indicate masks, and yellow dots mark positive point prompts. 

\clearpage

\subsection{Additional One-Shot Segmentation Comparisons}
\label{sec:supp_perseg_qualitative}

\begin{figure*}[h]
    \centering
    \includegraphics[width=0.92\textwidth]{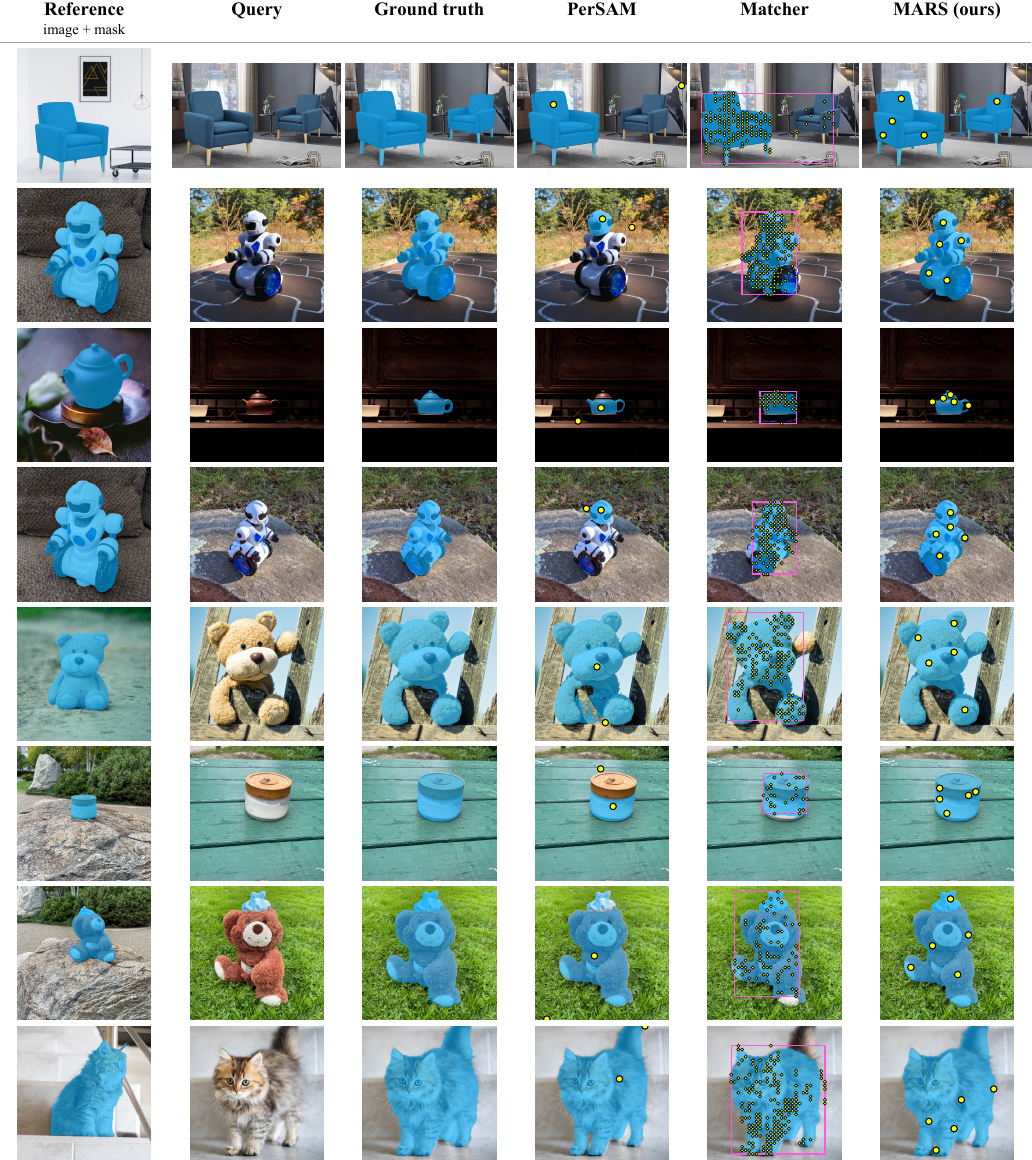}
    \caption{\textbf{Additional one-shot segmentation comparisons on PerSeg.}}
    \label{fig:supp_perseg_qualitative}
\end{figure*}

Figure~\ref{fig:supp_perseg_qualitative} supplements the one-shot segmentation comparison in the main paper with six selected reference/query pairs from PerSeg. Each method receives the same reference image, reference mask, and query image. The query column shows the original image, while each prediction overlay displays that method's own saved point and box prompts. MARS uses five positive points generated by the correspondence matching and spatial partitioning described in Secs.~\ref{sec:supp_matching} and~\ref{sec:supp_partition}. In these examples, PerSAM omits large foreground regions for the robot toy and candle, while Matcher exhibits missing object parts and background leakage. MARS produces more complete masks that better follow the target contours.

